\pdfoutput=1
\documentclass{article}
\usepackage{iclr2027_conference,times}

\usepackage{amsmath,amsfonts,bm}

\def\eqref#1{equation~\ref{#1}}
\def\1{\bm{1}}

\DeclareMathAlphabet{\mathsfit}{\encodingdefault}{\sfdefault}{m}{sl}
\SetMathAlphabet{\mathsfit}{bold}{\encodingdefault}{\sfdefault}{bx}{n}

\usepackage{hyperref}
\usepackage{url}
\usepackage{booktabs}
\usepackage{multirow}
\usepackage{colortbl}
\usepackage{graphicx}
\usepackage{wrapfig}
\usepackage{capt-of}
\usepackage{needspace}
\usepackage{enumitem}
\usepackage[capitalise]{cleveref}

\title{BvhMesh: Face-First Mesh Generation on a Bounding Volume Hierarchy}

\author{Si-Tong Wei$^{1}$\thanks{Work done during an internship at Robbyant.}\hspace{4pt}, Ran Dan$^{1}$, Enyu Luo$^{1}$, Yinghao Xu$^{2,3}$, Baoquan Chen$^{1}$, Peng-Shuai Wang$^{1}$\thanks{Corresponding author.} \\[3pt]
$^{1}$Peking University \quad $^{2}$Hong Kong University of Science and Technology \quad $^{3}$Robbyant \\[2pt]
{\small\texttt{\{weisitong, baoquan\}@pku.edu.cn},\ \texttt{rdan25@stu.pku.edu.cn}} \\
{\small\texttt{\{noipjohnny, justimyhxu\}@gmail.com},\ \texttt{wangps@hotmail.com}}
}

\newcommand{\bvhmesh}{\textsc{BvhMesh} }
\definecolor{bestcell}{RGB}{225,240,255}
\newcommand{\best}[1]{\cellcolor{bestcell}#1}
\newcommand{\tablestyle}[2]{%
  \centering
  \small
  \setlength{\tabcolsep}{#1}%
  \renewcommand{\arraystretch}{#2}%
}

\iclrfinalcopy
\begin{document}

\maketitle

\begin{figure}[h]
  \vspace{-18pt}%
  \setlength{\abovecaptionskip}{5pt}
  \setlength{\belowcaptionskip}{0pt}
  \centering
  \includegraphics[width=\linewidth]{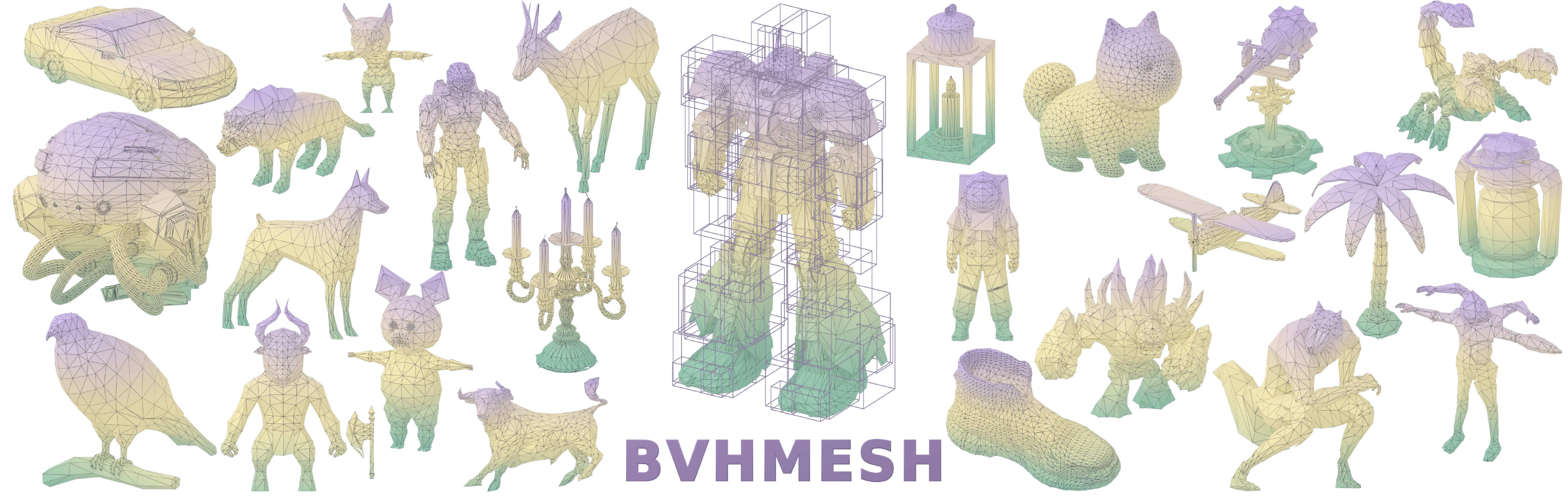}
  \caption{\bvhmesh generates artist-style meshes with high geometric fidelity and clean topology.}
  \par\vspace{-6pt}%
\end{figure}

\begin{abstract}
Artist-style meshes are compact and editable, but generating their continuous geometry and irregular connectivity efficiently remains challenging.
Field-based methods extract dense tessellations, whereas autoregressive methods directly generate compact meshes but decode sequentially.
Recent flow-based methods generate vertices in parallel and then recover faces from predicted connectivity, where edge errors can propagate into invalid surfaces.
We introduce \bvhmesh as a face-first flow-based framework that decodes triangles in parallel and stitches them into a mesh.
To make triangle prediction tractable, we organize triangles in an octree-aligned bounding volume hierarchy (OctBVH).
Its nested boxes provide local coordinate frames for coarse-to-fine geometry prediction, while octree alignment allows sparse convolutions to process the hierarchy.
A hierarchical VAE and conditional flow matching generate triangle soups from point clouds or images.
EdgeMatch then recovers connectivity through learned half-edge matching with explicit checks against non-manifold edges, duplicate faces, and collapsed triangles.
On Toys4K, \bvhmesh achieves state-of-the-art VAE reconstruction and artist-mesh generation under both point-cloud and image conditioning.
In point-cloud generation, its non-manifold edge ratio is zero versus $11.50\%$ for MeshFlow, while inference takes about $15$ seconds per mesh even beyond $10{,}000$ faces.
The code and trained models are available at \url{https://github.com/sig-pku/BvhMesh}.
\looseness=-1
\end{abstract}

\section{Introduction} \label{sec:intro}
Polygonal meshes are the native representation of modern graphics pipelines: they are compact, efficient to render, and support editing, animation, and simulation.
Learning to generate such a representation is challenging because meshes couple continuous vertex positions with discrete, irregular topology.
The central question is how to generate both efficiently.
\looseness=-1

Existing approaches face a trade-off between generation efficiency and connectivity quality.
Field-based methods generate volumetric fields
and extract meshes afterward~\citep{mescheder2019occupancy,peng2020convolutional,xiong2024octfusion,xiang2025trellis}.
These methods scale well to complex geometry, but iso-surface extraction typically produces dense, topology-agnostic tessellations that require simplification and remeshing.
Autoregressive methods instead generate compact, artist-style meshes, typically using vertex- or coordinate-level tokens~\citep{siddiqui2024meshgpt,chen2025meshanything,wang2026face}.
Improved tokenizations reuse vertices or local patches to shorten the sequence~\citep{chen2025meshanythingv2,weng2025compressive,xu2026strips} for better efficiency.
However, decoding remains sequential, limiting inference efficiency as mesh resolution grows.
\looseness=-1

A recent family of flow-based mesh generation methods improves efficiency by first generating mesh vertices in parallel then infer pairwise connectivity and recover faces~\citep{li2026meshflow,zhao2026lato,long2026lato2,wang2026polyflow,wang2026nexus}.
The face set is thus a derived quantity that is not predicted or constrained directly.
However, pairwise connectivity between vertices alone does not determine valid surface faces: a missing edge can remove several faces, while a spurious edge can create multiple unintended faces.
Face recovery may thus amplify connectivity errors into holes, overlapping faces, and non-manifold topology.
More expressive topology embeddings or face validation can mitigate these errors, but reliable connectivity recovery remains challenging.
\looseness=-1

In light of these challenges, we introduce \bvhmesh to generate meshes in a \emph{face-first} manner, while maintaining efficiency through parallel decoding with diffusion models.
The face-first design allows the model to directly predict triangles, rather than infer them from vertices and edges.
Predicting triangles in global coordinates, however, is difficult for generative models.
To this end, we draw on bounding volume hierarchies (BVHs), which are widely used in graphics to organize geometric primitives, to support hierarchical generation.
Their nested bounding boxes provide progressively finer local coordinate frames, allowing hierarchical quantization to reduce prediction complexity while retaining fine geometric detail.
However, conventional irregular BVHs lack a regular spatial grid and neighbor indexing, so existing learning methods, such as sparse convolutions~\citep{wang2017ocnn,choy2019minkowski,graham2018submanifold}, cannot be applied directly.
We therefore introduce an octree-aligned BVH representation, OctBVH, enabling a hierarchical VAE to decode triangle geometry from coarse to fine using octree-based sparse convolutions~\citep{wang2017ocnn}.
\looseness=-1

To further reduce connectivity errors, we introduce a novel edge-based approach for stitching the generated triangles.
We also incorporate explicit topology checks during stitching to reject connections that would introduce non-manifold edges, duplicate faces, or collapsed triangles.
For generation, we fine-tune a two-stage flow-based generative method~\citep{xiang2025trellis2};
during inference, triangles are decoded in parallel, significantly reducing the computational cost associated with sequential face-by-face decoding.
\looseness=-1

Experiments on the held-out benchmark demonstrate state-of-the-art performance in point-cloud- and image-conditioned artist-mesh generation, as well as VAE mesh reconstruction.
Beyond geometric fidelity, our framework better preserves thin structures and openings, with less redundant surface coverage than vertex-first baselines.
In point-cloud-conditioned generation, the measured non-manifold edge ratio is zero, compared with $11.50\%$ for MeshFlow (\cref{fig:method-comparison}).
Generation remains efficient at approximately $15$ seconds per mesh, including outputs with more than $10{,}000$ faces, and is roughly an order of magnitude faster than TreeMeshGPT at around $5{,}000$ faces (\cref{fig:inference-time}).
Our main contributions are:
\looseness=-1
\begin{itemize}[leftmargin=16pt,itemsep=2pt]
    \item[-] We introduce OctBVH, an octree-aligned BVH with nested local coordinate frames that supports accurate, parallel triangle generation through a hierarchical VAE and flow priors.
\looseness=-1
    \item[-] We propose EdgeMatch to recover connectivity through learned one-to-one edge matching with explicit topology checks.
\looseness=-1
    \item[-] We validate the effectiveness of OctBVH and EdgeMatch across mesh reconstruction, pointcloud- and image-conditioned artist-mesh generation, and ablations, achieving state-of-the-art geometric fidelity, clean topology, and fast parallel inference.
\looseness=-1
\end{itemize}

\section{Related Work} \label{sec:related}
\subsection{Field-based 3D Generation and Mesh Extraction}
Field-based 3D generative models have achieved high-fidelity shape synthesis across voxel grids, triplanes, and implicit neural functions~\citep{sdfusion,gupta2023triplane,jun2023shape}.
More recent 3D-native representations, exemplified by 3DShape2VecSet and TRELLIS, use compact VecSets, sparse structured latents, or octrees for scalable, high-quality generation, including on large, open-category datasets~\citep{zhang2023shape2vecset,zhang2024clay,hunyuan3d2025,ren2024xcube,xiong2024octfusion,xiang2025trellis,xiang2025trellis2,wei2025octgpt}.
Most of these methods obtain polygonal meshes by decoding an intermediate grid field with algorithms such as Marching Cubes, Dual Contouring, DMTet, or FlexiCubes~\citep{lorensen1987marching,ju2002dual,shen2021dmtet,shen2023flexicubes}; field-free structured decoders such as TRELLIS.2 also derive connectivity from spatial grid-incidence rules~\citep{xiang2025trellis2}.
Consequently, geometric fidelity does not directly translate into production-ready topology.
Triangles are placed according to grid resolution and local extraction cases, typically producing dense, irregular tessellations rather than the sparse edge flow and semantically aligned loops found in artist-authored meshes.
Feature-aware dual grids preserve sharp creases, but sub-voxel details remain limited by spatial resolution~\citep{xiang2025trellis2}.
The extracted meshes therefore offer little direct control over connectivity and commonly require simplification or remeshing before downstream use.
Recent topology-aware fields, including TriFlow and Mesh BDF, learn artist-style connectivity as surface signals, with meshes recovered through field-guided extraction~\citep{li2026triflow,song2026meshbdf}.
\looseness=-1

\subsection{Autoregressive Native-Mesh Generation}
Autoregressive methods instead model native mesh elements explicitly.
PolyGen established the vertex--face factorization of mesh sequences, and MeshGPT introduced learned geometric tokens for triangle-mesh generation~\citep{nash2020polygen,siddiqui2024meshgpt}.
Subsequent methods improve scalability through adjacency-aware traversal, vertex reuse or component decoupling, and hierarchical or patch-based processing including MeshAnything V2 and BPT~\citep{chen2025meshanything,chen2025meshanythingv2,tang2025edgerunner,weng2025compressive,lionar2025treemeshgpt,xu2025meshmosaic,lin2026meshripple,kim2026fastmesh,hao2024meshtron,zhao2025deepmesh}.
FACE combines latent diffusion with an autoregressive decoder that represents each triangle as one token~\citep{wang2026face}.
These methods directly produce compact meshes with artist-style tessellation, but all retain an ordered autoregressive stage.
Within that stage, each token depends on its predecessors, precluding fully parallel decoding and causing latency to grow with the number of causal steps, which typically increases with mesh complexity.
Compressed tokenizations reduce these steps but do not remove the dependency; long contexts remain costly, serialization order affects learning, and early errors can influence subsequent predictions.
\looseness=-1

\subsection{Parallel Native-Mesh Generation and Connectivity}
Diffusion and flow-matching methods enable parallel native-mesh generation.
Vertex-first models, including LATO, LATO.2, PolyFlow, Nexus, and MeshFlow by Li et al., recover faces from predicted vertex connectivity~\citep{zhao2026lato,long2026lato2,wang2026polyflow,wang2026nexus,li2026meshflow}.
Connectivity errors can therefore yield missing or spurious faces; Nexus additionally validates candidate faces using higher-order features.
PolyDiff, MeshCraft, and MeshFlow by Sun et al. instead generate face-level representations or triangle soups~\citep{alliegro2023polydiff,he2025meshcraft,sun2026meshflow}.
These avoid graph-based face recovery, but predict faces directly in global space while shared vertices remain implicit; the latter uses denoising and proximity-based merging, which alone does not guarantee edge-manifoldness.
Complementary approaches include differentiable face selection in DMesh and DMesh++~\citep{son2024dmesh,son2025dmeshpp} and cyclic half-edge connectivity in SpaceMesh, which guarantees edge-manifoldness while deriving faces from vertex neighborhoods~\citep{shen2024spacemesh}.
BVHMesh instead directly generates a spatially hierarchical face set with OctBVH; EdgeMatch stitches its existing half-edges through partial one-to-one matching.
Hard checks preserve this face set while preventing non-manifold edges, duplicate indexed faces, and vertex-collapsed faces.
\looseness=-1

\section{Method} \label{sec:method}

\begin{figure}[t]
  \vspace{0pt}%
  \setlength{\abovecaptionskip}{5pt}
  \setlength{\belowcaptionskip}{0pt}
  \centering
  \includegraphics[width=\linewidth]{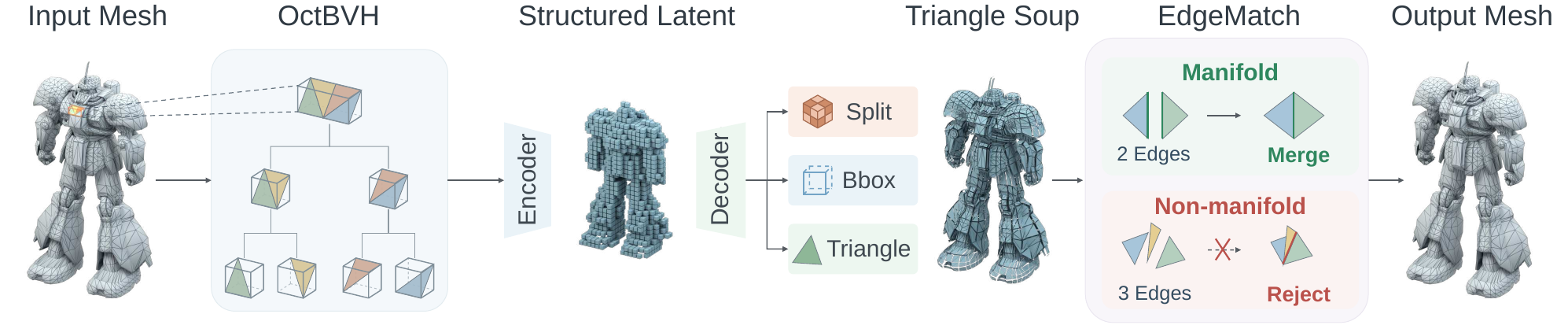}
  \caption{Overview of \bvhmesh VAE. The input mesh is represented by octree-aligned bounding volume hierarchy (OctBVH) and encoded into structured latents; the decoder predicts the octree, bounding boxes, and leaf triangles to produce triangle soups, which EdgeMatch stitches through learned one-to-one half-edge matching and topology-constrained merging into the output mesh. \looseness=-1}
  \label{fig:pipeline}
  \par\vspace{0pt}%
\end{figure}

\bvhmesh generates a triangle mesh in three stages, illustrated in \cref{fig:pipeline}.
Two conditional flow-matching models first generate sparse voxels and structured latents (\cref{sec:method:generation}).
A hierarchical VAE then decodes latents into an octree-aligned bounding volume hierarchy (OctBVH) whose parent nodes carry bounding boxes and finest-level nodes carry explicit triangles (\cref{sec:method:repr}).
Finally, EdgeMatch pairs the half-edges of the resulting triangle soup and merges each matched pair under topological constraints (\cref{sec:method:stitch}).
\looseness=-1

\subsection{Face-First Mesh Generation} \label{sec:method:facefirst}

Recent flow-based mesh generators~\citep{li2026meshflow,zhao2026lato,long2026lato2,wang2026polyflow,wang2026nexus} adopt a \emph{vertex-first} pipeline:
they generate vertices and topology features, then predict pairwise connectivity and recover faces.
Variable vertex degrees make connectivity prediction a challenging many-to-many matching problem, and recovering faces from the predicted graph cannot explicitly constrain topology validity.
A missing edge can prevent adjacent faces from being recovered, while a spurious edge can form additional triangles with vertices connected to both endpoints, potentially leading to holes or redundant surface coverage.\looseness=-1

\bvhmesh instead adopts a \emph{face-first} pipeline: it generates explicit triangles, pairs half-edges, and merges corresponding corners into shared vertices.
Each predicted triangle already specifies its internal connectivity, leaving the shared-edge relationships between faces to be recovered.
Whereas a vertex can have a variable number of neighbors, each half-edge in a manifold mesh has at most one partner.
Connectivity recovery thus reduces to a partial one-to-one matching problem, followed by topology checks rejecting merges that would create collapsed or duplicate faces or non-manifold edges.
Although errors in geometry and connectivity remain possible, this formulation simplifies connectivity inference by restricting it to constrained matching between half-edges.
\looseness=-1

\begin{figure}[t]
  \vspace{0pt}%
  \setlength{\abovecaptionskip}{5pt}
  \setlength{\belowcaptionskip}{0pt}
  \centering
  \includegraphics[width=\linewidth]{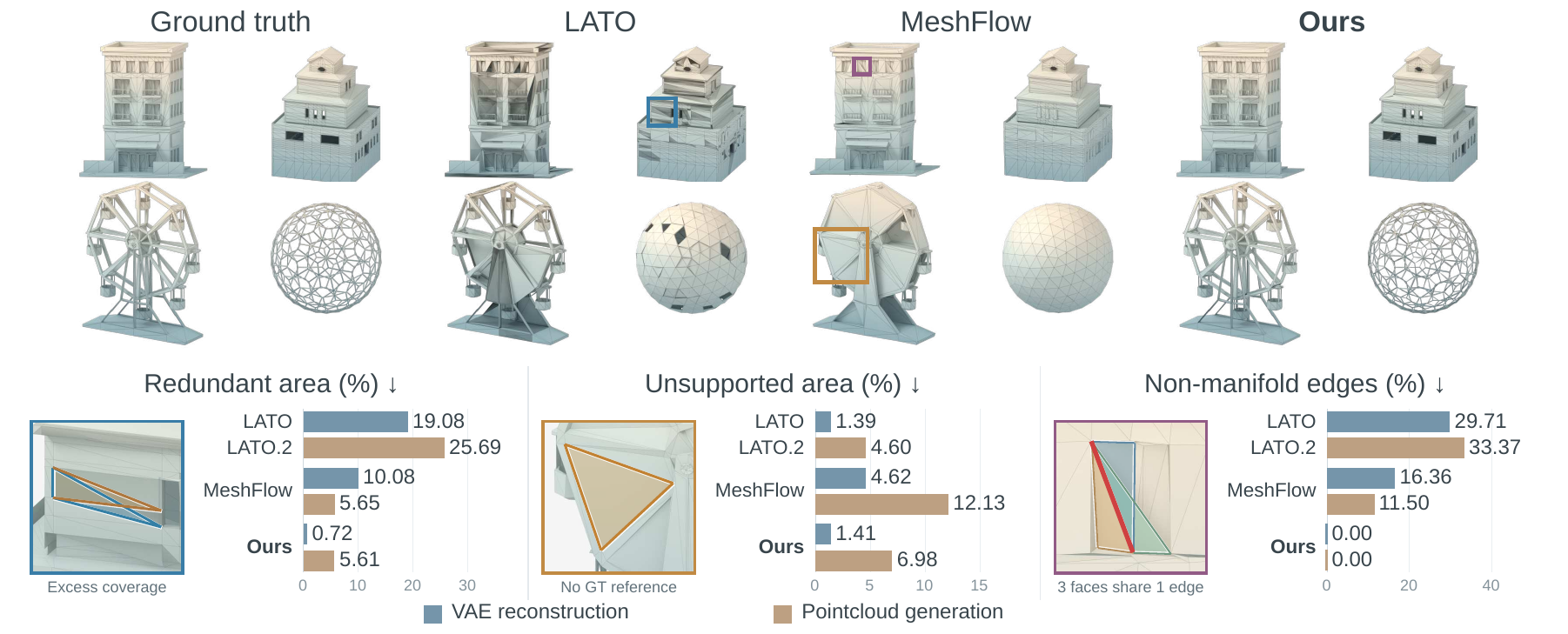}
  \caption{Comparison of face-first and vertex-first methods. Top: VAE reconstructions of held-out examples, with colored boxes marking redundant surfaces, unsupported surfaces, and non-manifold edges. Bottom: enlarged views of the artifact regions and the corresponding quantitative metrics, averaged over the held-out Toys4K dataset. LATO is evaluated only for VAE reconstruction, and LATO.2 only for pointcloud-conditioned generation. \looseness=-1}
  \label{fig:method-comparison}
  \par\vspace{2pt}%
\end{figure}

\Cref{fig:method-comparison} shows that vertex-first methods spuriously fill the openings in thin structures such as the Ferris wheel and lattice sphere, whereas \bvhmesh preserves these openings and produces a face layout close to the ground truth.
We also enlarge the highlighted artifacts and compare redundant area, unsupported area, and non-manifold edge percentage, averaged over the held-out Toys4K dataset.
\bvhmesh achieves zero non-manifold edges and reduces redundant area in VAE reconstruction to $0.72\%$, compared with $10.08\%$ for MeshFlow and $19.08\%$ for LATO, while also yielding $0.00$ non-manifold vertices and $100\%$ winding-consistent meshes in both reconstruction and generation.
Ambiguous half-edges remain unmerged as local boundaries rather than forming invalid connections, keeping every component clean and manifold.
\looseness=-1

\subsection{Octree-Aligned BVH Representation} \label{sec:method:repr}

Predicting triangle coordinates globally requires modeling both overall placement and local shape.
We utilize nested BVH boxes to provide progressively finer local coordinate frames, decomposing geometry prediction across scales.
\looseness=-1

\paragraph{OctBVH construction.}
We align the BVH with an octree to support octree-based convolutions and attention on its otherwise irregular hierarchy.
Given a mesh normalized to $[-1,1]^3$, we build an octree over triangle centroids.
The tree is dense through depth $D_{\mathrm{full}}$; beyond this depth, only occupied cells are retained until $D_{\max}$.
Each occupied node at depths $D_{\mathrm{bbox}}$ through $D_{\max}$ stores an axis-aligned bounding box enclosing all triangles in its subtree, and each occupied leaf additionally stores one triangle.
The octree defines the parent--child structure, while the bounding boxes follow the triangle extents and may extend beyond their corresponding octree cells.
At the fine resolution of $2^{D_{\max}}$ cells per axis, nearly all occupied leaves contain a single triangle centroid.
\looseness=-1

\begin{figure}[t]
  \vspace{0pt}%
  \setlength{\abovecaptionskip}{5pt}
  \setlength{\belowcaptionskip}{0pt}
  \centering
  \includegraphics[width=\linewidth]{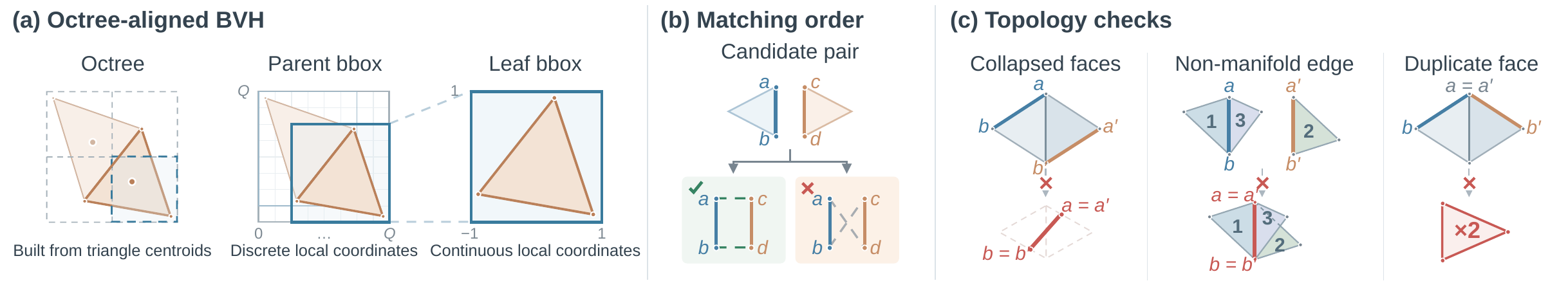}
  \caption{Details of the OctBVH representation and EdgeMatch.
  (a) An octree built over triangle centroids (left, shown in 2D), quantized bounding-box coordinates in the parent frame (middle), and continuous triangle coordinates in the leaf frame (right).
  (b) Two scored endpoint correspondences; the check and cross mark the selected and unselected choices.
  (c) Rejected merges including collapse faces, non-manifold edges, or duplicate faces. \looseness=-1}
  \label{fig:method-details}
  \par\vspace{0pt}%
\end{figure}

\paragraph{Hierarchical coordinates.}
Directly regressing continuous coordinates for both bounding boxes and triangles leads to error accumulation through the hierarchy.
We combine discrete bounding boxes with continuous triangle coordinates
to simplify prediction at each level while preserving fine geometric detail.
As illustrated in \cref{fig:method-details}(a), we quantize each child box within its parent frame using \(Q\) bins per axis, rounding lower bounds down and upper bounds up to preserve enclosure of the subtree geometry.
At the finest level, triangle vertices use continuous coordinates within their leaf boxes, allowing direct geometric supervision such as normal, edge and area losses.
Following prior mesh generators~\citep{siddiqui2024meshgpt,chen2025meshanythingv2,lin2026meshripple,sun2026meshflow}, we canonically sort each triangle's three corners by their $x$--$y$--$z$ coordinates before OctBVH construction.
This establishes deterministic one-to-one targets for coordinate regression without the optimization instability of permutation-invariant losses, while consistent face winding is recovered during stitching.
\looseness=-1

\paragraph{Hierarchical OctBVH VAE.}
Our VAE reconstructs the OctBVH hierarchy and its geometric attributes using OctFormer stages within each octree depth~\citep{wang2023octformer}.
Across depths, we adapt the spatial-to-channel (S2C) downsampling and channel-to-spatial (C2S) upsampling residual shortcuts of DC-AE and TRELLIS.2~\citep{chen2025dcae,xiang2025trellis2} to octrees using O-CNN~\citep{wang2017ocnn} and eight-child folding and unfolding.
The encoder compresses the OctBVH into structured latents on occupied nodes at $64$ resolution.
The decoder predicts the eight child-occupancy bits as a $256$-way split class, quantized box coordinates with a causal MLP~\citep{lionar2025treemeshgpt}, and continuous triangle coordinates with a linear head.
We supervise split and box predictions with cross-entropy, and triangle geometry with coordinate, normal, edge-length, and area losses.
The full VAE training objective combines the reconstruction terms with a KL regularizer:
\looseness=-1
\[
  \mathcal{L} = \mathcal{L}_{\mathrm{split}} + \mathcal{L}_{\mathrm{bbox}} + \mathcal{L}_{\mathrm{tri}} + \lambda_{\mathrm{kl}}\mathcal{L}_{\mathrm{KL}}.
\]
\looseness=-1

\subsection{EdgeMatch: Topology-Constrained Stitching} \label{sec:method:stitch}

Recovering connectivity from the decoded triangle soups amounts to a partial one-to-one matching among half-edges and merging the corresponding endpoints.
Stitching solely based on geometric distances and thresholding can incorrectly merge nearby but separate surfaces.
EdgeMatch instead uses a learnable matching head to predict connections and topology checks to reject invalid merges.
\looseness=-1

\paragraph{Denoising and Matching heads.}
An OctBVH-based network encodes the input soup once to extract a feature $h_c\in\mathbb{R}^C$ for each triangle corner $c$, shared by the denoising and matching heads.
The denoising head predicts coordinate offsets to refine the triangle geometry before matching.
We retrieve candidate half-edge pairs by KNN search on the denoised edge midpoints.
A candidate pair of half-edges $(a,b)$ and $(c,d)$ admits two endpoint correspondences (\cref{fig:method-details}(b)),
and we score each correspondence separately with the same network:
\looseness=-1
\[
s_{\parallel}=F_{\mathrm{match}}(h_a,h_c;\,h_b,h_d),\qquad
s_{\times}=F_{\mathrm{match}}(h_a,h_d;\,h_b,h_c).
\]
Here $F_{\mathrm{match}}$ is a small neural network that maps the four endpoint features to a score in $[0,1]$, measuring half-edge compatibility under the specified endpoint correspondence.
We use $\max(s_{\parallel},s_{\times})$ as the pair confidence and retain the higher-scoring correspondence for endpoint merging.
\looseness=-1

\paragraph{Topology-constrained matching.}
After candidate filtering, Blossom~\citep{edmonds1965paths} provides initial one-to-one matching proposals.
Each proposal is accepted only if merging both endpoint pairs in the current mesh creates no collapsed triangles, duplicate faces, or non-manifold edges (\cref{fig:method-details}(c)).
Merging corners only in pairs along matched half-edges also prevents isolated point-joins, keeping all vertices manifold.
Because stitching unoriented triangles can also close M\"obius-like loops with irreconcilable normal flips, we track the relative flip imposed by opposite traversal on each shared manifold edge and reject merges that create inconsistent cycles.
After matching, each group of merged corners becomes a shared vertex at the mean of their denoised coordinates, unmatched half-edges remain as boundary edges, and face orientations are unified per component.
\looseness=-1

\subsection{Generation Pipeline} \label{sec:method:generation}

We follow the two-stage conditional flow-matching architecture of TRELLIS.2~\citep{xiang2025trellis2} and fine-tune the models on our mesh dataset.
Given an image or pointcloud condition, the first stage generates a sparse voxel structure occupied by triangle centroids, and the second generates OctBVH latents at occupied voxels.
The OctBVH VAE decodes these latents into triangles, which EdgeMatch stitches into the output mesh.
We use the Hunyuan3D-Omni pointcloud encoder~\citep{hunyuan3domni2025} for pointcloud conditioning and DINOv3~\citep{simeoni2025dinov3} for image conditioning.
\looseness=-1

\section{Experiments} \label{sec:result}

\subsection{Datasets} \label{sec:exp:data}

We train all our models on nearly 175K meshes assembled from Objaverse-XL~\citep{deitke2023objaversexl}, ABO~\citep{collins2022abo}, HSSD~\citep{khanna2024hssd}, and 3D-FUTURE~\citep{fu20213dfuture}.
Following prior work~\citep{zhao2026lato,wang2026polyflow}, we evaluate on Toys4K~\citep{stojanov2021toys4k}, which is unseen during training.
For both training and evaluation, we retain meshes with $100$--$20{,}000$ faces, at most $5\%$ of triangles exceeding the \textit{one-triangle-per-leaf} budget (\cref{sec:method:repr}), and mesh-quality filtering.
\looseness=-1

\begin{table}[t]
  \vspace{0pt}%
  \begin{minipage}[t]{0.485\linewidth}
    \vspace{0pt}%
    \setlength{\abovecaptionskip}{0pt}
    \setlength{\belowcaptionskip}{5pt}
    \caption{Pointcloud-conditioned generation on Toys4K. Best results in blue. \looseness=-1}
    \label{tab:quantitative-comparison}
    \tablestyle{2pt}{1.1}\fontsize{8}{9.6}\selectfont
    \begin{tabular}{
      >{\raggedright\arraybackslash}p{60pt}
      *{3}{>{\raggedleft\arraybackslash}p{\dimexpr(\linewidth-60pt-8\tabcolsep)/3\relax}}
    }
      \toprule
      Method & CD $\downarrow$ & HD $\downarrow$ & NC $\uparrow$ \\
      \midrule
      MeshAnythingV2 & 72.68 & 344.2 & 0.745 \\
      BPT            & 17.72 & 112.6 & 0.902 \\
      TreeMeshGPT    & 18.93 & 124.2 & 0.884 \\
      DeepMesh       & 30.47 & 169.4 & 0.855 \\
      MeshRipple     & 22.68 & 144.7 & 0.875 \\
      FastMesh       & 30.31 & 173.2 & 0.830 \\
      MeshFlow       & 11.17 & 72.6 & 0.893 \\
      LATO.2         & 9.02 & 69.7 & 0.900 \\
      \midrule
      Ours           & \best{8.29} & \best{64.7} & \best{0.941} \\
      \bottomrule
    \end{tabular}
    \par\vspace{0pt}%
  \end{minipage}
  \hfill
  \begin{minipage}[t]{0.485\linewidth}
    \vspace{0pt}%
    \setlength{\abovecaptionskip}{0pt}
    \setlength{\belowcaptionskip}{5pt}
    \caption{VAE reconstruction on Toys4K. Best results in blue. \looseness=-1}
    \label{tab:mesh-vae-comparison}
    \tablestyle{2pt}{1.57}\fontsize{8}{9.6}\selectfont
    \begin{tabular}{
      >{\raggedright\arraybackslash}p{60pt}
      *{3}{>{\raggedleft\arraybackslash}p{\dimexpr(\linewidth-60pt-8\tabcolsep)/3\relax}}
    }
      \toprule
      Method & CD $\downarrow$ & HD $\downarrow$ & NC $\uparrow$ \\
      \midrule
      MeshGPT   & 28.91 & 163.2 & 0.882 \\
      TRELLIS   & 8.55 & 77.0 & 0.938 \\
      PivotMesh & 12.32 & 56.3 & 0.901 \\
      MeshFlow  & 8.14 & 40.5 & 0.940 \\
      LATO      & 5.66 & 53.5 & 0.965 \\
      \midrule
      Ours      & \best{4.75} & \best{25.8} & \best{0.972} \\
      \bottomrule
    \end{tabular}
    \par\vspace{0pt}%
  \end{minipage}
  \par\vspace{0pt}%
\end{table}

\subsection{VAE Reconstruction} \label{sec:exp:vae}

We evaluate mesh reconstruction on Toys4K using our OctBVH VAE followed by EdgeMatch.
We report Chamfer Distance (CD, $L_1$), sampled Hausdorff Distance (HD), and Normal Consistency (NC), with all CD and HD values scaled by $10^3$ throughout the paper.
As shown in \cref{tab:mesh-vae-comparison}, our method achieves the best results on all three geometric metrics.
Relative to the strongest baseline for each metric, we reduce CD by $16.1\%$ over LATO and HD by $36.3\%$ over MeshFlow.
The qualitative comparison and topology analysis in \cref{sec:method:facefirst} further highlight the advantages of our face-first formulation in reducing redundant surface coverage and preserving thin structures.
\looseness=-1

\subsection{Pointcloud-Conditioned Generation} \label{sec:exp:pc}

\begin{figure}[t]
  \vspace{0pt}%
  \setlength{\abovecaptionskip}{5pt}
  \setlength{\belowcaptionskip}{0pt}
  \centering
  \includegraphics[width=\linewidth]{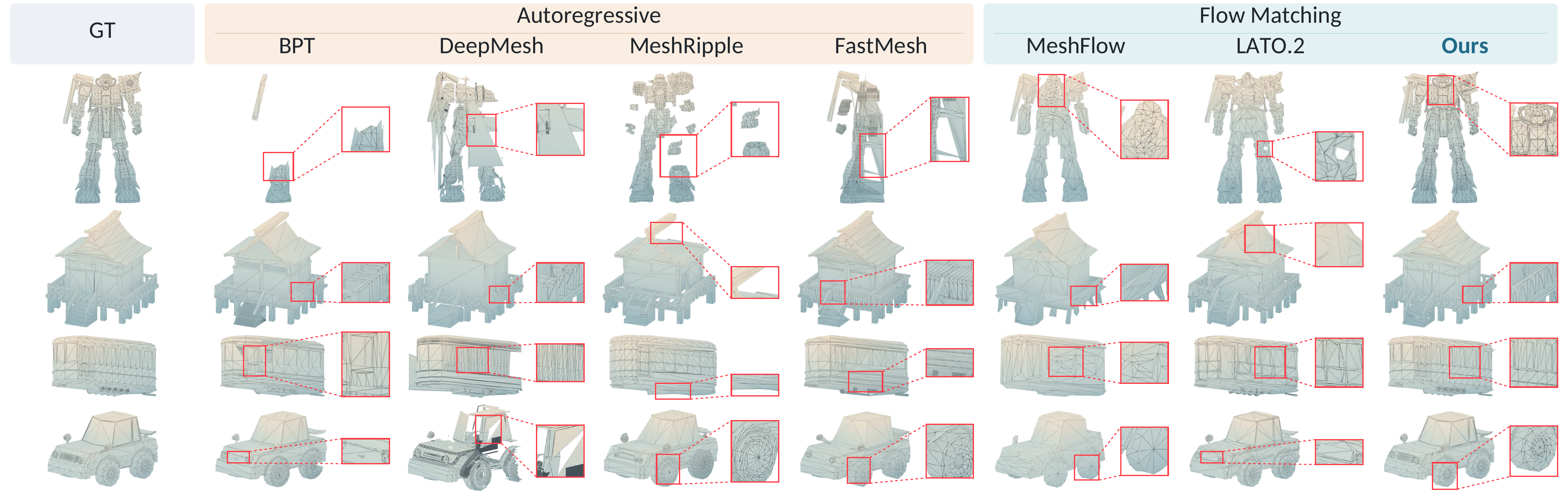}
  \caption{Qualitative comparison of pointcloud-conditioned generation. Insets enlarge regions to show local geometry and connectivity. \looseness=-1}
  \label{fig:pc-gallery}
  \par\vspace{0pt}%
\end{figure}

In \cref{tab:quantitative-comparison}, our method achieves the best results on all three metrics, reducing CD by $8.1\%$ and HD by $7.2\%$ relative to LATO.2, the strongest baseline on both distance metrics.
\Cref{fig:pc-gallery} highlights differences in fine geometric detail and local connectivity.
MeshFlow simplifies the robot's torso, the building's railings, and the vehicle's front grille.
BPT and MeshRipple omit substantial parts of the robot, while DeepMesh leaves the vehicle's cabin incomplete.
Our results retain more of these structures and local details.
\looseness=-1

\subsection{Image-Conditioned Generation} \label{sec:exp:img}

In addition to CD, HD, and NC, we report ULIP-Sim and Uni3D-Sim for image--shape agreement and normal-map FID for rendered appearance.
\Cref{tab:image-comparison} compares field-based generators, cascades that feed TRELLIS-generated point clouds into artist-mesh generators, and native image-conditioned topology generators.
\looseness=-1

Among the artist-mesh generators, ours is best on every metric, ahead of both the cascaded methods (MeshFlow, BPT) and the native method LATO.2.
In particular, our image--shape agreement improves over the native vertex-first baseline LATO.2 by $10.4\%$ in ULIP-Sim and $31.3\%$ in Uni3D-Sim.
Our geometric fidelity is comparable to TRELLIS and TRELLIS.2, with image--shape agreement close to TRELLIS, while using only $5{,}965$ faces per mesh on average, roughly $92\times$ and $1{,}100\times$ fewer, respectively.
\looseness=-1

\Cref{fig:img-gallery} shows the qualitative comparison.
The TRELLIS column is included for reference only: its tessellation is so dense that the wireframe is nearly opaque.
MeshFlow produces a jagged chair-seat boundary and simplified wheel geometry, and LATO.2 produces irregular edge patterns around the chair spindles and hamburger layers.
BPT produces incomplete structures including a broken chair spindle, fragmented hamburger layers, and an open bottle boundary.
Our results preserve the chair spindles and wheel-rim structure while producing more coherent hamburger layers and more regular edge layouts on the bottle.
\looseness=-1

\begin{table}[t]
  \vspace{0pt}%
  \setlength{\abovecaptionskip}{0pt}
  \setlength{\belowcaptionskip}{5pt}
  \caption{Quantitative comparison of image-conditioned generation on Toys4K. \#Faces is the mean face count per mesh. Best results among artist-mesh outputs are highlighted in light blue; the field-based rows are references rather than competitors. \looseness=-1}
  \label{tab:image-comparison}
  \tablestyle{3pt}{1.1}\fontsize{8}{9.6}\selectfont
  \begin{tabular}{lcccccrr}
    \toprule
    \multirow{2}{*}{Method}
      & \multicolumn{3}{c}{Geometry}
      & \multicolumn{2}{c}{Image agreement}
      & \multirow{2}{*}{FID $\downarrow$}
      & \multirow{2}{*}{\#Faces} \\
    \cmidrule(lr){2-4}\cmidrule(lr){5-6}
      & CD $\downarrow$ & HD $\downarrow$ & NC $\uparrow$
      & ULIP $\uparrow$ & Uni3D $\uparrow$ & & \\
    \midrule
    \multicolumn{8}{l}{\textit{Field-based image-to-3D}} \\
    TRELLIS   & 58.12 & 278.4 & 0.759 & 0.2977 & 0.2387 & 9.79 & 551{,}609 \\
    TRELLIS.2 & 52.86 & 252.7 & 0.776 & 0.3124 & 0.2678 & 8.05 & 6{,}605{,}189 \\
    \midrule
    \multicolumn{8}{l}{\textit{TRELLIS dense mesh $\rightarrow$ artist mesh}} \\
    MeshFlow  & 60.36 & 282.1 & 0.751 & 0.2820 & 0.2284 & 24.57 & 1{,}265 \\
    BPT       & 108.50 & 449.1 & 0.683 & 0.2369 & 0.1935 & 24.11 & 2{,}106 \\
    \multicolumn{8}{l}{\textit{Native topology generation}} \\
    LATO.2    & 58.74 & 293.2 & 0.738 & 0.2647 & 0.1762 & 27.66 & 8{,}626 \\
    Ours      & \best{53.54} & \best{263.8} & \best{0.761} & \best{0.2921} & \best{0.2314} & \best{22.89} & 5{,}965 \\
    \bottomrule
  \end{tabular}
  \par\vspace{0pt}%
\end{table}

\begin{figure}[t]
  \vspace{0pt}%
  \setlength{\abovecaptionskip}{5pt}
  \setlength{\belowcaptionskip}{0pt}
  \centering
  \includegraphics[width=\linewidth]{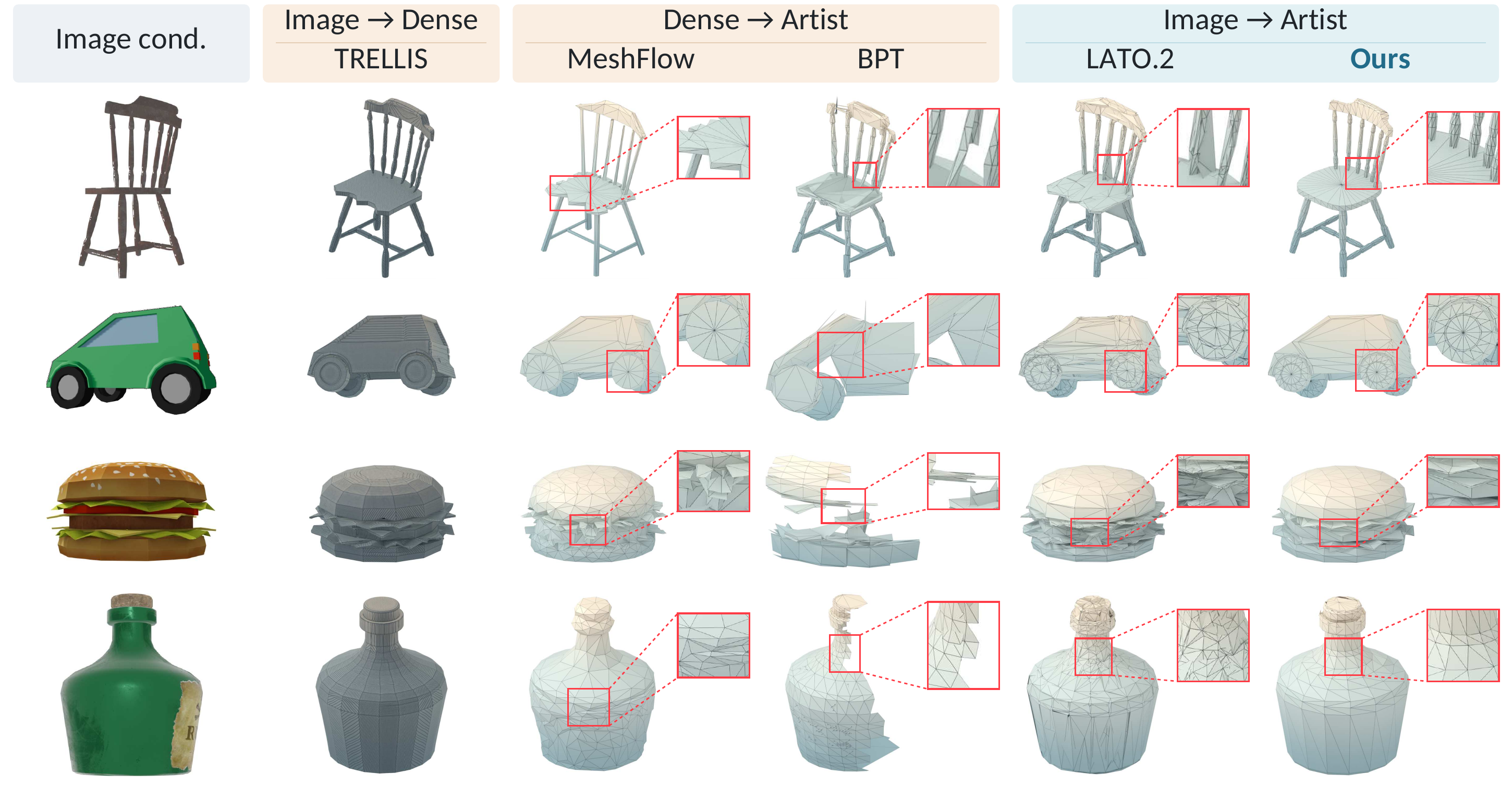}
  \caption{Qualitative comparison of image-conditioned generation. Insets enlarge regions to show local geometry and connectivity. \looseness=-1}
  \label{fig:img-gallery}
  \par\vspace{0pt}%
\end{figure}

\subsection{Ablation Studies} \label{sec:exp:ablation}

\begin{figure}[t]
  \vspace{0pt}%
  \centering
  \begin{minipage}[b]{0.50\linewidth}
    \vspace{0pt}%
    \setlength{\abovecaptionskip}{5pt}
    \setlength{\belowcaptionskip}{0pt}
    \centering
    \includegraphics[width=\linewidth]{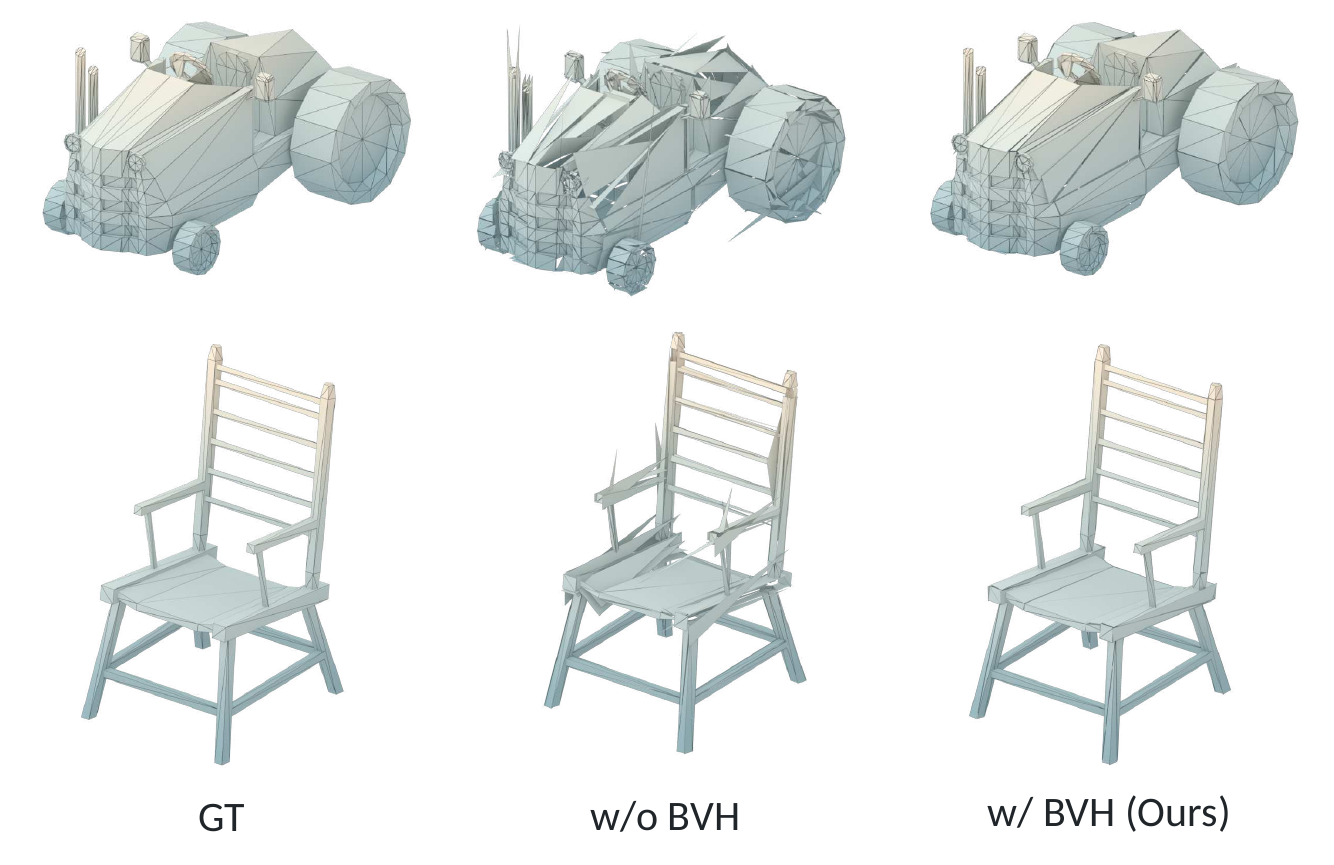}
    \caption{Ablation of OctBVH on VAE reconstruction. Left: ground truth. Middle: w/o OctBVH with discrete global triangle coordinates. Right: our full OctBVH representation. \looseness=-1}
    \label{fig:ablation-vae}
    \par\vspace{0pt}%
  \end{minipage}\hfill
  \begin{minipage}[b]{0.45\linewidth}
    \vspace{0pt}%
    \setlength{\abovecaptionskip}{5pt}
    \setlength{\belowcaptionskip}{0pt}
    \centering
    \includegraphics[width=\linewidth]{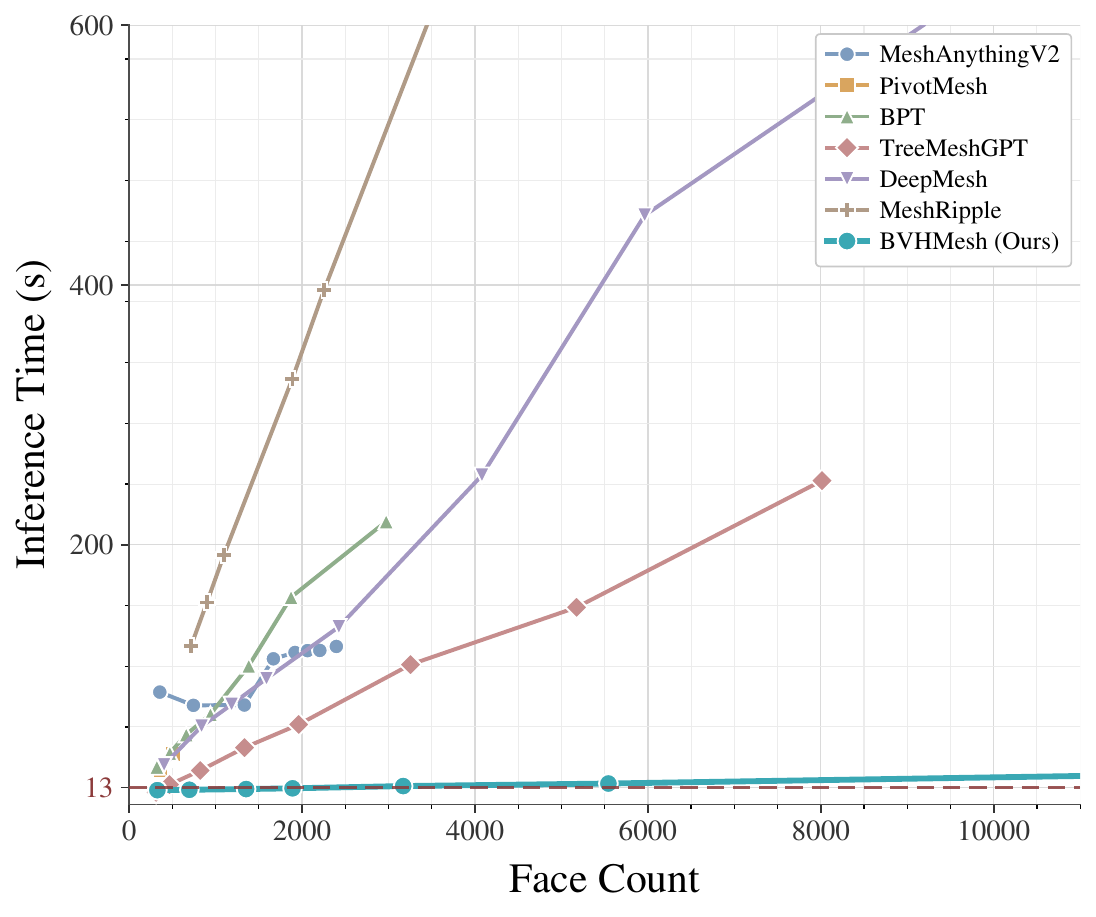}
    \caption{Inference time comparison with autoregressive methods across face counts.\looseness=-1}
    \label{fig:inference-time}
    \par\vspace{0pt}%
  \end{minipage}
  \vspace{0pt}
\end{figure}

\paragraph{Octree-aligned BVH.}

\Cref{tab:ablation-vae} evaluates two design choices: hierarchical local coordinates and the combination of discrete boxes with continuous triangles.
All variants use the same VAE backbone and are evaluated on the decoded triangle soups before EdgeMatch.
The variants without OctBVH retain the octree structure but predict global triangle coordinates at leaf nodes; OctBVH instead predicts boxes relative to their parents and triangles within leaf boxes.
For discrete triangle coordinates, we use a quantization resolution of $512$ in the global frame and $64$ in the local leaf-box frame.
\looseness=-1

Introducing OctBVH improves all three reconstruction metrics over direct global-coordinate prediction.
Discretizing bounding boxes further reduces CD from $23.41$ to $4.95$, supporting the combination of hierarchical local frames and discrete box prediction to simplify learning and mitigate error accumulation across levels.
With discrete boxes, replacing discrete triangle coordinates with continuous coordinates enables geometric supervision through normal, edge-length, and area losses and reduces CD from $17.04$ to $4.95$.
\Cref{fig:ablation-vae} illustrates the resulting geometric fidelity: our model reconstructs the tractor's body and the chair's slender supports with substantially fewer surface breaks and spurious spikes than the variant without OctBVH.
\looseness=-1

\begingroup
\setlength{\intextsep}{4pt}
\setlength{\columnsep}{8pt}
\begin{wraptable}[12]{R}{0.60\columnwidth}
  \vspace{0pt}%
  \setlength{\abovecaptionskip}{0pt}
  \setlength{\belowcaptionskip}{5pt}
  \caption{Ablation of OctBVH representation and coordinate quantization. All metrics are evaluated on triangle soups before EdgeMatch. \looseness=-1}
  \label{tab:ablation-vae}
  \tablestyle{2pt}{1.1}\fontsize{8}{9.6}\selectfont
  \begin{tabular}{lllccc}
    \toprule
    Representation & Box coords. & Triangle coords.
      & CD $\downarrow$ & HD $\downarrow$ & NC $\uparrow$ \\
    \midrule
    w/o OctBVH & -- & Discrete & 42.94 & 268.0 & 0.828 \\
    w/o OctBVH & -- & Continuous & 35.27 & 235.8 & 0.706 \\
    w/ OctBVH & Continuous & Continuous & 23.41 & 132.5 & 0.807 \\
    w/ OctBVH & Discrete & Discrete & 17.04 & 126.1 & 0.871 \\
    \midrule
    w/ OctBVH (Ours) & Discrete & Continuous
      & \best{4.95} & \best{29.7} & \best{0.971} \\
    \bottomrule
  \end{tabular}
  \par\vspace{3pt}%
\end{wraptable}

\paragraph{EdgeMatch components.}
Geometric metrics such as CD do not fully capture connectivity errors, and VAE outputs do not retain ground-truth half-edge correspondences.
We therefore perturb ground-truth triangle soups while preserving these correspondences to evaluate matching precision and recall directly.
\Cref{tab:ablation-edgematch} cumulatively enables EdgeMatch components on the same 200 Toys4K ground-truth meshes at different noise levels.
\textit{Baseline} matches half-edges by thresholding geometric distance. For each half-edge, it retrieves $k=20$ candidates and scores each pair by the sum of Euclidean distances between corresponding endpoints, choosing the endpoint correspondence that minimizes this sum. All pairs with scores below a threshold are welded.
\textit{+ One-to-one match} accepts pairs greedily in ascending order of the same distance scores, with each half-edge used at most once.
\textit{+ Topology} adds topology checks before merging, while retaining greedy pairing.
\textit{+ Blossom} replaces greedy initialization with global one-to-one matching over candidate half-edge pairs.
\textit{+ Matching head} replaces distance-based scoring with learnable corner embeddings and $F_{\mathrm{match}}$ to obtain more accurate matching scores.
\textit{+ Denoising head} additionally predicts corner offsets, using the refined coordinates for candidate retrieval and averaging merged corners into shared vertices.
\looseness=-1

The baseline's high recall at low noise is misleading: it accepts many incorrect pairs.
One-to-one matching and topology checks reject invalid merges and improve matching precision.
The matching head further improves both precision and recall, indicating that learned compatibility better identifies true half-edge partners than geometric distance.
The denoising head refines corner positions and is most beneficial at high noise.
\looseness=-1
\par
\endgroup

\begin{table}[t]
  \vspace{0pt}%
  \setlength{\abovecaptionskip}{4pt}
  \setlength{\belowcaptionskip}{5pt}
  \caption{Ablation of EdgeMatch components. P/R/F1 are reported as percentages. Best results are highlighted in blue. \looseness=-1}
  \label{tab:ablation-edgematch}
  \tablestyle{1.2pt}{1.1}\fontsize{8}{9.6}\selectfont
  \begin{tabular*}{\linewidth}{@{\extracolsep{\fill}}l*{18}{c}@{}}
    \toprule
    \multirow{2}{*}{Variant}
      & \multicolumn{6}{c}{$\sigma=0.004$} & \multicolumn{6}{c}{$\sigma=0.012$}
      & \multicolumn{6}{c}{$\sigma=0.020$} \\
    \cmidrule(lr){2-7}\cmidrule(lr){8-13}\cmidrule(lr){14-19}
      & CD$\downarrow$ & NC$\uparrow$ & HD$\downarrow$ & P$\uparrow$ & R$\uparrow$ & F1$\uparrow$
      & CD$\downarrow$ & NC$\uparrow$ & HD$\downarrow$ & P$\uparrow$ & R$\uparrow$ & F1$\uparrow$
      & CD$\downarrow$ & NC$\uparrow$ & HD$\downarrow$ & P$\uparrow$ & R$\uparrow$ & F1$\uparrow$ \\
    \midrule
    Baseline
      & 34.55 & 0.888 & 242.0 & 37.4 & \best{99.8} & 47.8
      & 18.80 & 0.878 & 126.6 & 38.1 & 43.4 & 33.6
      & 16.20 & 0.817 & 88.2 & 27.1 & 6.6 & 8.0 \\
    + One-to-one match
      & 4.42 & 0.967 & 23.4 & 88.6 & 88.8 & 88.7
      & 8.36 & 0.905 & 46.9 & 58.6 & 57.2 & 57.9
      & 13.80 & 0.846 & 69.6 & 40.1 & 30.1 & 34.3 \\
    + Topology
      & 4.36 & 0.970 & 17.2 & 91.5 & 86.9 & 89.0
      & 7.59 & 0.907 & 36.6 & 63.4 & 54.0 & 58.2
      & 13.44 & 0.832 & 68.4 & 43.3 & 27.9 & 33.9 \\
    + Blossom
      & 4.33 & 0.970 & 17.0 & 92.0 & 88.7 & 90.2
      & 7.33 & 0.910 & 35.4 & 63.8 & 56.3 & 59.7
      & 13.41 & 0.834 & 68.1 & 43.1 & 28.5 & 34.3 \\
    + Matching head
      & 4.17 & 0.974 & \best{15.8} & \best{96.6} & 94.9 & \best{95.7}
      & 6.09 & 0.939 & 25.5 & 81.4 & \best{76.7} & \best{78.9}
      & 11.64 & 0.875 & 62.4 & 66.1 & 51.5 & 57.8 \\
    + Denoising head
      & \best{4.16} & \best{0.976} & 15.9 & 96.0 & 94.1 & 95.0
      & \best{5.34} & \best{0.961} & \best{21.9} & \best{81.4} & 75.1 & 78.0
      & \best{7.33} & \best{0.941} & \best{33.1} & \best{66.3} & \best{57.1} & \best{61.2} \\
    \bottomrule
  \end{tabular*}
  \par\vspace{0pt}%
\end{table}

\subsection{Inference Efficiency} \label{sec:exp:runtime}

BVHMesh avoids serial face-by-face decoding and uses a fixed number of flow steps.
As shown in \cref{fig:inference-time}, autoregressive inference time increases rapidly with mesh resolution.
In contrast, BVHMesh remains nearly constant at around $15$ seconds per mesh throughout the tested range, including meshes with more than $10{,}000$ faces.
All inference times are measured on an NVIDIA RTX 5090 GPU with batch size $1$, covering the complete pipeline from the conditioning input to the final mesh.
\looseness=-1

\section{Conclusion} \label{sec:conclusion}
We presented \bvhmesh, a face-first framework for efficient artist-mesh generation conditioned on point clouds or images.
OctBVH simplifies triangle prediction through nested local coordinate frames and hierarchical quantization, preserving fine geometry while enabling sparse convolutions and transformers through octree alignment.
EdgeMatch simplifies connectivity recovery into learned one-to-one half-edge matching, with explicit topology checks that reject merges creating non-manifold edges, duplicate faces, or collapsed triangles.
Experiments demonstrate state-of-the-art reconstruction and conditional artist-mesh generation, with better preservation of thin structures and openings and reduced redundant surface coverage.
Parallel triangle decoding keeps inference efficient at approximately $15$ seconds per mesh, even for outputs exceeding $10{,}000$ faces.
\looseness=-1

\subsection*{AI use statement}
We used GPT-6 to assist with drafting and polishing the manuscript.
The authors take full responsibility for all content of this work, including AI-assisted text, claims, code, and data.
\looseness=-1

\subsection*{Reproducibility statement}
The main paper and appendix document our method and experimental setup to support reproducibility.
Our code and trained model weights are publicly available at \url{https://github.com/sig-pku/BvhMesh}.
\Cref{sec:method} describes the representation, model architecture, and training objectives, and \cref{sec:exp:data} specifies the data sources and mesh filtering criteria.
\Cref{sec:exp:impl,sec:exp:settings} provide additional implementation details, optimization settings, training resources, and inference configurations.
\Cref{sec:exp:metrics} defines the evaluation metrics and details the surface sampling and rendering protocols.
\looseness=-1

\bibliography{src/ref/reference}

\begin{thebibliography}{60}
\providecommand{\natexlab}[1]{#1}
\providecommand{\url}[1]{\texttt{#1}}
\expandafter\ifx\csname urlstyle\endcsname\relax
  \providecommand{\doi}[1]{doi: #1}\else
  \providecommand{\doi}{doi: \begingroup \urlstyle{rm}\Url}\fi

\bibitem[Alliegro et~al.(2023)Alliegro, Siddiqui, Tommasi, and
  Nie{\ss}ner]{alliegro2023polydiff}
Antonio Alliegro, Yawar Siddiqui, Tatiana Tommasi, and Matthias Nie{\ss}ner.
\newblock {PolyDiff}: Generating {3D} polygonal meshes with diffusion models.
\newblock \emph{arXiv preprint arXiv:2312.11417}, 2023.

\bibitem[Chen et~al.(2025{\natexlab{a}})Chen, Cai, Chen, Xie, Yang, Tang, Li,
  and Han]{chen2025dcae}
Junyu Chen, Han Cai, Junsong Chen, Enze Xie, Shang Yang, Haotian Tang, Muyang
  Li, and Song Han.
\newblock Deep compression autoencoder for efficient high-resolution diffusion
  models.
\newblock In \emph{ICLR}, 2025{\natexlab{a}}.

\bibitem[Chen et~al.(2025{\natexlab{b}})Chen, He, Huang, Ye, Chen, Tang, Cai,
  Yang, Yu, Lin, and Zhang]{chen2025meshanything}
Yiwen Chen, Tong He, Di~Huang, Weicai Ye, Sijin Chen, Jiaxiang Tang, Zhongang
  Cai, Lei Yang, Gang Yu, Guosheng Lin, and Chi Zhang.
\newblock {MeshAnything}: Artist-created mesh generation with autoregressive
  transformers.
\newblock In \emph{ICLR}, 2025{\natexlab{b}}.

\bibitem[Chen et~al.(2025{\natexlab{c}})Chen, Wang, Luo, Wang, Chen, Zhu,
  Zhang, and Lin]{chen2025meshanythingv2}
Yiwen Chen, Yikai Wang, Yihao Luo, Zhengyi Wang, Zilong Chen, Jun Zhu, Chi
  Zhang, and Guosheng Lin.
\newblock {MeshAnything V2}: Artist-created mesh generation with adjacent mesh
  tokenization.
\newblock In \emph{ICCV}, 2025{\natexlab{c}}.

\bibitem[Cheng et~al.(2023)Cheng, Lee, Tulyakov, Schwing, and Gui]{sdfusion}
Yen-Chi Cheng, Hsin-Ying Lee, Sergey Tulyakov, Alexander~G. Schwing, and
  Liang-Yan Gui.
\newblock {SDFusion}: Multimodal {3D} shape completion, reconstruction, and
  generation.
\newblock In \emph{CVPR}, 2023.

\bibitem[Choy et~al.(2019)Choy, Gwak, and Savarese]{choy2019minkowski}
Christopher Choy, JunYoung Gwak, and Silvio Savarese.
\newblock {4D} spatio-temporal {ConvNets}: {Minkowski} convolutional neural
  networks.
\newblock In \emph{CVPR}, 2019.

\bibitem[Collins et~al.(2022)Collins, Goel, Deng, Luthra, Xu, Gundogdu, Zhang,
  Vicente, Dideriksen, Arora, Guillaumin, and Malik]{collins2022abo}
Jasmine Collins, Shubham Goel, Kenan Deng, Achleshwar Luthra, Leon Xu, Erhan
  Gundogdu, Xi~Zhang, Tomas F.~Yago Vicente, Thomas Dideriksen, Himanshu Arora,
  Matthieu Guillaumin, and Jitendra Malik.
\newblock {ABO}: Dataset and benchmarks for real-world {3D} object
  understanding.
\newblock In \emph{CVPR}, 2022.

\bibitem[Deitke et~al.(2023)Deitke, Liu, Wallingford, Ngo, Michel, Kusupati,
  Fan, Laforte, Voleti, Gadre, VanderBilt, Kembhavi, Vondrick, Gkioxari,
  Ehsani, Schmidt, and Farhadi]{deitke2023objaversexl}
Matt Deitke, Ruoshi Liu, Matthew Wallingford, Huong Ngo, Oscar Michel, Aditya
  Kusupati, Alan Fan, Christian Laforte, Vikram Voleti, Samir~Yitzhak Gadre,
  Eli VanderBilt, Aniruddha Kembhavi, Carl Vondrick, Georgia Gkioxari, Kiana
  Ehsani, Ludwig Schmidt, and Ali Farhadi.
\newblock {Objaverse-XL}: A universe of {10M+} {3D} objects.
\newblock In \emph{NeurIPS}, 2023.

\bibitem[Edmonds(1965)]{edmonds1965paths}
Jack Edmonds.
\newblock Paths, trees, and flowers.
\newblock \emph{Canadian Journal of Mathematics}, 17:\penalty0 449--467, 1965.
\newblock \doi{10.4153/CJM-1965-045-4}.

\bibitem[Fu et~al.(2021)Fu, Jia, Gao, Gong, Zhao, Maybank, and
  Tao]{fu20213dfuture}
Huan Fu, Rongfei Jia, Lin Gao, Mingming Gong, Binqiang Zhao, Steve Maybank, and
  Dacheng Tao.
\newblock {3D-FUTURE}: {3D} furniture shape with {TextURE}.
\newblock \emph{Int. J. Comput. Vis.}, 129:\penalty0 3313--3337, 2021.

\bibitem[Graham et~al.(2018)Graham, Engelcke, and van~der
  Maaten]{graham2018submanifold}
Benjamin Graham, Martin Engelcke, and Laurens van~der Maaten.
\newblock {3D} semantic segmentation with submanifold sparse convolutional
  networks.
\newblock In \emph{CVPR}, 2018.

\bibitem[Gupta et~al.(2023)Gupta, Xiong, Nie, Jones, and
  O{\u{g}}uz]{gupta2023triplane}
Anchit Gupta, Wenhan Xiong, Yixin Nie, Ian Jones, and Barlas O{\u{g}}uz.
\newblock {3DGen}: Triplane latent diffusion for textured mesh generation.
\newblock \emph{arXiv preprint arXiv:2303.05371}, 2023.

\bibitem[Hao et~al.(2024)Hao, Romero, Lin, and Liu]{hao2024meshtron}
Zekun Hao, David~W. Romero, Tsung-Yi Lin, and Ming-Yu Liu.
\newblock {Meshtron}: High-fidelity, artist-like {3D} mesh generation at scale.
\newblock \emph{arXiv preprint arXiv:2412.09548}, 2024.

\bibitem[He et~al.(2025)He, Chen, Huang, Liu, Huang, Ouyang, Yuan, and
  Li]{he2025meshcraft}
Xianglong He, Junyi Chen, Di~Huang, Zexiang Liu, Xiaoshui Huang, Wanli Ouyang,
  Chun Yuan, and Yangguang Li.
\newblock {MeshCraft}: Exploring efficient and controllable mesh generation
  with flow-based {DiTs}.
\newblock \emph{arXiv preprint arXiv:2503.23022}, 2025.

\bibitem[Ju et~al.(2002)Ju, Losasso, Schaefer, and Warren]{ju2002dual}
Tao Ju, Frank Losasso, Scott Schaefer, and Joe Warren.
\newblock Dual contouring of {Hermite} data.
\newblock \emph{ACM Trans. Graph. (SIGGRAPH)}, 21\penalty0 (3):\penalty0
  339--346, 2002.

\bibitem[Jun \& Nichol(2023)Jun and Nichol]{jun2023shape}
Heewoo Jun and Alex Nichol.
\newblock {Shap-E}: Generating conditional {3D} implicit functions.
\newblock \emph{arXiv preprint arXiv:2305.02463}, 2023.

\bibitem[{Kenney}(n.d.)]{kenneyassets}
{Kenney}.
\newblock {Kenney Assets}, n.d.
\newblock URL \url{https://kenney.nl/assets}.
\newblock Accessed: 2026-09-26.

\bibitem[Khanna et~al.(2024)Khanna, Mao, Jiang, Haresh, Shacklett, Batra,
  Clegg, Undersander, Chang, and Savva]{khanna2024hssd}
Mukul Khanna, Yongsen Mao, Hanxiao Jiang, Sanjay Haresh, Brennan Shacklett,
  Dhruv Batra, Alexander Clegg, Eric Undersander, Angel~X. Chang, and Manolis
  Savva.
\newblock Habitat synthetic scenes dataset ({HSSD-200}): An analysis of {3D}
  scene scale and realism tradeoffs for {ObjectGoal} navigation.
\newblock In \emph{CVPR}, pp.\  16384--16393, 2024.

\bibitem[Kim et~al.(2026)Kim, Lan, Fortes, Chen, and Pan]{kim2026fastmesh}
Jeonghwan Kim, Yushi Lan, Armando Fortes, Yongwei Chen, and Xingang Pan.
\newblock {FastMesh}: Efficient artistic mesh generation via component
  decoupling.
\newblock In \emph{3DV}, 2026.

\bibitem[Li et~al.(2026{\natexlab{a}})Li, Erko{\c{c}}, Sirigatti, Rosov, Li,
  Dai, and Nie{\ss}ner]{li2026triflow}
Haoxuan Li, Ziya Erko{\c{c}}, Daniele Sirigatti, Vladislav Rosov, Lei Li,
  Angela Dai, and Matthias Nie{\ss}ner.
\newblock {TriFlow}: Generating artist-like {3D} mesh topology via
  nearest-vertex vector fields.
\newblock \emph{arXiv preprint arXiv:2606.20131}, 2026{\natexlab{a}}.

\bibitem[Li et~al.(2026{\natexlab{b}})Li, Toisoul, Monnier, Shapovalov, Ranjan,
  Tan, and Vedaldi]{li2026meshflow}
Weiyu Li, Antoine Toisoul, Tom Monnier, Roman Shapovalov, Rakesh Ranjan, Ping
  Tan, and Andrea Vedaldi.
\newblock {MeshFlow}: Efficient artistic mesh generation via {MeshVAE} and
  flow-based diffusion transformer.
\newblock In \emph{CVPR}, 2026{\natexlab{b}}.
\newblock Highlight.

\bibitem[Lin et~al.(2026)Lin, Long, Guo, Zhang, Yang, Guo, Yang, Li, Zhang,
  Nie{\ss}ner, and Yang]{lin2026meshripple}
Junkai Lin, Hang Long, Huipeng Guo, Jielei Zhang, Jiayi Yang, Tianle Guo, Yang
  Yang, Jianwen Li, Wenxiao Zhang, Matthias Nie{\ss}ner, and Wei Yang.
\newblock {MeshRipple}: Structured autoregressive generation of artist-meshes.
\newblock In \emph{CVPR}, pp.\  12706--12718, 2026.

\bibitem[Lionar et~al.(2025)Lionar, Liang, and Lee]{lionar2025treemeshgpt}
Stefan Lionar, Jiabin Liang, and Gim~Hee Lee.
\newblock {TreeMeshGPT}: Artistic mesh generation with autoregressive tree
  sequencing.
\newblock In \emph{CVPR}, 2025.

\bibitem[Long et~al.(2026)Long, Zhao, Lin, Zhang, Guo, Liang, Xu, Hladk{\'y},
  Nie{\ss}ner, Hu, and Yang]{long2026lato2}
Hang Long, Tianhao Zhao, Junkai Lin, Youjia Zhang, Huipeng Guo, Rendong Liang,
  Jiale Xu, Jozef Hladk{\'y}, Matthias Nie{\ss}ner, Yuanming Hu, and Wei Yang.
\newblock {LATO.2}: Factorized {3D} mesh generation with vertex and topology
  flow.
\newblock \emph{arXiv preprint arXiv:2607.10623}, 2026.

\bibitem[Lorensen \& Cline(1987)Lorensen and Cline]{lorensen1987marching}
William~E. Lorensen and Harvey~E. Cline.
\newblock {Marching Cubes}: A high resolution {3D} surface construction
  algorithm.
\newblock In \emph{SIGGRAPH}, 1987.

\bibitem[Mescheder et~al.(2019)Mescheder, Oechsle, Niemeyer, Nowozin, and
  Geiger]{mescheder2019occupancy}
Lars Mescheder, Michael Oechsle, Michael Niemeyer, Sebastian Nowozin, and
  Andreas Geiger.
\newblock Occupancy networks: Learning {3D} reconstruction in function space.
\newblock In \emph{CVPR}, 2019.

\bibitem[Nash et~al.(2020)Nash, Ganin, Eslami, and Battaglia]{nash2020polygen}
Charlie Nash, Yaroslav Ganin, S.~M.~Ali Eslami, and Peter~W. Battaglia.
\newblock {PolyGen}: An autoregressive generative model of {3D} meshes.
\newblock In \emph{ICML}, 2020.

\bibitem[{OSM2World contributors}(n.d.)]{osm2world}
{OSM2World contributors}.
\newblock {OSM2World}, n.d.
\newblock URL \url{https://www.osm2world.org/}.
\newblock Accessed: 2026-09-26.

\bibitem[Peng et~al.(2020)Peng, Niemeyer, Mescheder, Pollefeys, and
  Geiger]{peng2020convolutional}
Songyou Peng, Michael Niemeyer, Lars Mescheder, Marc Pollefeys, and Andreas
  Geiger.
\newblock Convolutional occupancy networks.
\newblock In \emph{ECCV}, 2020.

\bibitem[Ren et~al.(2024)Ren, Huang, Zeng, Museth, Fidler, and
  Williams]{ren2024xcube}
Xuanchi Ren, Jiahui Huang, Xiaohui Zeng, Ken Museth, Sanja Fidler, and Francis
  Williams.
\newblock {XCube}: Large-scale {3D} generative modeling using sparse voxel
  hierarchies.
\newblock In \emph{CVPR}, 2024.

\bibitem[Shen et~al.(2021)Shen, Gao, Yin, Liu, and Fidler]{shen2021dmtet}
Tianchang Shen, Jun Gao, Kangxue Yin, Ming-Yu Liu, and Sanja Fidler.
\newblock Deep marching tetrahedra: A hybrid representation for high-resolution
  {3D} shape synthesis.
\newblock In \emph{NeurIPS}, 2021.

\bibitem[Shen et~al.(2023)Shen, Munkberg, Hasselgren, Yin, Wang, Chen, Gojcic,
  Fidler, Sharp, and Gao]{shen2023flexicubes}
Tianchang Shen, Jacob Munkberg, Jon Hasselgren, Kangxue Yin, Zian Wang,
  Wenzheng Chen, Zan Gojcic, Sanja Fidler, Nicholas Sharp, and Jun Gao.
\newblock Flexible isosurface extraction for gradient-based mesh optimization.
\newblock \emph{ACM Trans. Graph. (SIGGRAPH)}, 42\penalty0 (4), 2023.
\newblock \doi{10.1145/3592430}.

\bibitem[Shen et~al.(2024)Shen, Li, Law, Atzmon, Fidler, Lucas, Gao, and
  Sharp]{shen2024spacemesh}
Tianchang Shen, Zhaoshuo Li, Marc Law, Matan Atzmon, Sanja Fidler, James Lucas,
  Jun Gao, and Nicholas Sharp.
\newblock {SpaceMesh}: A continuous representation for learning manifold
  surface meshes.
\newblock In \emph{SIGGRAPH Asia 2024 Conference Papers}, 2024.
\newblock \doi{10.1145/3680528.3687634}.

\bibitem[Siddiqui et~al.(2024)Siddiqui, Alliegro, Artemov, Tommasi, Sirigatti,
  Rosov, Dai, and Nie{\ss}ner]{siddiqui2024meshgpt}
Yawar Siddiqui, Antonio Alliegro, Alexey Artemov, Tatiana Tommasi, Daniele
  Sirigatti, Vladislav Rosov, Angela Dai, and Matthias Nie{\ss}ner.
\newblock {MeshGPT}: Generating triangle meshes with decoder-only transformers.
\newblock In \emph{CVPR}, 2024.

\bibitem[Sim{\'e}oni et~al.(2025)Sim{\'e}oni, Vo, Seitzer, Baldassarre, Oquab,
  Jose, Khalidov, Szafraniec, Yi, Ramamonjisoa, Massa, Haziza, Wehrstedt, Wang,
  Darcet, Moutakanni, Sentana, Roberts, Vedaldi, Tolan, Brandt, Couprie,
  Mairal, J{\'e}gou, Labatut, and Bojanowski]{simeoni2025dinov3}
Oriane Sim{\'e}oni, Huy~V. Vo, Maximilian Seitzer, Federico Baldassarre, Maxime
  Oquab, Cijo Jose, Vasil Khalidov, Marc Szafraniec, Seungeun Yi, Micha{\"e}l
  Ramamonjisoa, Francisco Massa, Daniel Haziza, Luca Wehrstedt, Jianyuan Wang,
  Timoth{\'e}e Darcet, Th{\'e}o Moutakanni, Leonel Sentana, Claire Roberts,
  Andrea Vedaldi, Jamie Tolan, John Brandt, Camille Couprie, Julien Mairal,
  Herv{\'e} J{\'e}gou, Patrick Labatut, and Piotr Bojanowski.
\newblock {DINOv3}.
\newblock \emph{arXiv preprint arXiv:2508.10104}, 2025.

\bibitem[Son et~al.(2024)Son, Gadelha, Zhou, Xu, Lin, and Zhou]{son2024dmesh}
Sanghyun Son, Matheus Gadelha, Yang Zhou, Zexiang Xu, Ming~C. Lin, and Yi~Zhou.
\newblock {DMesh}: A differentiable mesh representation.
\newblock In \emph{NeurIPS}, 2024.

\bibitem[Son et~al.(2025)Son, Gadelha, Zhou, Fisher, Xu, Qiao, Lin, and
  Zhou]{son2025dmeshpp}
Sanghyun Son, Matheus Gadelha, Yang Zhou, Matthew Fisher, Zexiang Xu, Yi-Ling
  Qiao, Ming~C. Lin, and Yi~Zhou.
\newblock {DMesh++}: An efficient differentiable mesh for complex shapes.
\newblock In \emph{ICCV}, 2025.

\bibitem[Song et~al.(2026)Song, Weng, Zhang, Zhao, and Gao]{song2026meshbdf}
Gaochao Song, Haohan Weng, Luo Zhang, Zibo Zhao, and Shenghua Gao.
\newblock Mesh {BDF}: Barycentric dominance field for {3D} native mesh
  generation.
\newblock \emph{arXiv preprint arXiv:2606.31777}, 2026.

\bibitem[Stojanov et~al.(2021)Stojanov, Thai, and Rehg]{stojanov2021toys4k}
Stefan Stojanov, Anh Thai, and James~M. Rehg.
\newblock Using shape to categorize: Low-shot learning with an explicit shape
  bias.
\newblock In \emph{CVPR}, 2021.

\bibitem[Sun et~al.(2026)Sun, Nakayama, Yan, Huang, Rush, Guibas, Wetzstein,
  Liao, and Yang]{sun2026meshflow}
Qi~Sun, Kiyohiro Nakayama, Jing~Nathan Yan, Qixing Huang, Alexander Rush,
  Leonidas Guibas, Gordon Wetzstein, Jing Liao, and Guandao Yang.
\newblock {MeshFlow}: Mesh generation with equivariant flow matching.
\newblock In \emph{ACM SIGGRAPH Conference Papers}, 2026.

\bibitem[Tang et~al.(2025)Tang, Li, Hao, Liu, Zeng, Liu, and
  Zhang]{tang2025edgerunner}
Jiaxiang Tang, Zhaoshuo Li, Zekun Hao, Xian Liu, Gang Zeng, Ming-Yu Liu, and
  Qinsheng Zhang.
\newblock {EdgeRunner}: Auto-regressive auto-encoder for artistic mesh
  generation.
\newblock In \emph{ICLR}, 2025.

\bibitem[{Tencent Hunyuan3D Team}(2025{\natexlab{a}})]{hunyuan3d2025}
{Tencent Hunyuan3D Team}.
\newblock {Hunyuan3D 2.0}: Scaling diffusion models for high resolution
  textured {3D} assets generation.
\newblock \emph{arXiv preprint arXiv:2501.12202}, 2025{\natexlab{a}}.

\bibitem[{Tencent Hunyuan3D Team}(2025{\natexlab{b}})]{hunyuan3domni2025}
{Tencent Hunyuan3D Team}.
\newblock {Hunyuan3D-Omni}: A unified framework for controllable generation of
  {3D} assets.
\newblock \emph{arXiv preprint arXiv:2509.21245}, 2025{\natexlab{b}}.

\bibitem[Wang et~al.(2026{\natexlab{a}})Wang, Weng, Ye, Lei, Li, Zhao, Lai,
  Zhang, Yang, Chen, Guo, and Luo]{wang2026polyflow}
Chunshi Wang, Haohan Weng, Junliang Ye, Biwen Lei, Yang Li, Zibo Zhao, Zeqiang
  Lai, Kaiyi Zhang, Yunhan Yang, Zhuo Chen, Chunchao Guo, and Yawei Luo.
\newblock {PolyFlow}: Continuous topology embedding flow matching for
  artist-style mesh generation.
\newblock \emph{arXiv preprint arXiv:2606.30673}, 2026{\natexlab{a}}.

\bibitem[Wang et~al.(2026{\natexlab{b}})Wang, Guo, Liu, Zou, Zhang, Quan,
  Liang, Cao, and Yan]{wang2026face}
Hanxiao Wang, Yuan-Chen Guo, Ying-Tian Liu, Zi-Xin Zou, Biao Zhang, Weize Quan,
  Ding Liang, Yan-Pei Cao, and Dong-Ming Yan.
\newblock {FACE}: A face-based autoregressive representation for high-fidelity
  and efficient mesh generation.
\newblock \emph{arXiv preprint arXiv:2603.01515}, 2026{\natexlab{b}}.

\bibitem[Wang et~al.(2026{\natexlab{c}})Wang, Liu, Guo, Feng, Zou, Liang,
  Zhang, and Cao]{wang2026nexus}
Hanxiao Wang, Ying-Tian Liu, Yuan-Chen Guo, Qi-Yuan Feng, Zi-Xin Zou, Ding
  Liang, Biao Zhang, and Yan-Pei Cao.
\newblock {Nexus}: Native mesh generation with diffusion.
\newblock \emph{arXiv preprint arXiv:2607.13563}, 2026{\natexlab{c}}.

\bibitem[Wang(2023)]{wang2023octformer}
Peng-Shuai Wang.
\newblock {OctFormer}: Octree-based transformers for {3D} point clouds.
\newblock \emph{ACM Trans. Graph. (SIGGRAPH)}, 42\penalty0 (4), 2023.

\bibitem[Wang et~al.(2017)Wang, Liu, Guo, Sun, and Tong]{wang2017ocnn}
Peng-Shuai Wang, Yang Liu, Yu-Xiao Guo, Chun-Yu Sun, and Xin Tong.
\newblock {O-CNN}: Octree-based convolutional neural networks for {3D} shape
  analysis.
\newblock \emph{ACM Trans. Graph. (SIGGRAPH)}, 36\penalty0 (4), 2017.

\bibitem[Wei et~al.(2025)Wei, Wang, Zhou, Chen, and Wang]{wei2025octgpt}
Si-Tong Wei, Rui-Huan Wang, Chuan-Zhi Zhou, Baoquan Chen, and Peng-Shuai Wang.
\newblock {OctGPT}: Octree-based multiscale autoregressive models for {3D}
  shape generation.
\newblock \emph{arXiv preprint arXiv:2504.09975}, 2025.

\bibitem[Weng et~al.(2025{\natexlab{a}})Weng, Wang, Zhang, Chen, and
  Zhu]{weng2025pivotmesh}
Haohan Weng, Yikai Wang, Tong Zhang, C.~L.~Philip Chen, and Jun Zhu.
\newblock {PivotMesh}: Generic {3D} mesh generation via pivot vertices
  guidance.
\newblock In \emph{ICLR}, 2025{\natexlab{a}}.

\bibitem[Weng et~al.(2025{\natexlab{b}})Weng, Zhao, Lei, Yang, Liu, Lai, Chen,
  Liu, Jiang, Guo, Zhang, Gao, and Chen]{weng2025compressive}
Haohan Weng, Zibo Zhao, Biwen Lei, Xianghui Yang, Jian Liu, Zeqiang Lai, Zhuo
  Chen, Yuhong Liu, Jie Jiang, Chunchao Guo, Tong Zhang, Shenghua Gao, and
  C.~L.~Philip Chen.
\newblock Scaling mesh generation via compressive tokenization.
\newblock In \emph{CVPR}, 2025{\natexlab{b}}.

\bibitem[Xiang et~al.(2025{\natexlab{a}})Xiang, Chen, Xu, Wang, Lv, Deng, Zhu,
  Dong, Zhao, Yuan, and Yang]{xiang2025trellis2}
Jianfeng Xiang, Xiaoxue Chen, Sicheng Xu, Ruicheng Wang, Zelong Lv, Yu~Deng,
  Hongyuan Zhu, Yue Dong, Hao Zhao, Nicholas~Jing Yuan, and Jiaolong Yang.
\newblock Native and compact structured latents for {3D} generation.
\newblock \emph{arXiv preprint arXiv:2512.14692}, 2025{\natexlab{a}}.

\bibitem[Xiang et~al.(2025{\natexlab{b}})Xiang, Lv, Xu, Deng, Wang, Zhang,
  Chen, Tong, and Yang]{xiang2025trellis}
Jianfeng Xiang, Zelong Lv, Sicheng Xu, Yu~Deng, Ruicheng Wang, Bowen Zhang,
  Dong Chen, Xin Tong, and Jiaolong Yang.
\newblock Structured {3D} latents for scalable and versatile {3D} generation.
\newblock In \emph{CVPR}, 2025{\natexlab{b}}.

\bibitem[Xiong et~al.(2024)Xiong, Wei, Zheng, Cao, Lian, and
  Wang]{xiong2024octfusion}
Bojun Xiong, Si-Tong Wei, Xin-Yang Zheng, Yan-Pei Cao, Zhouhui Lian, and
  Peng-Shuai Wang.
\newblock {OctFusion}: Octree-based diffusion models for {3D} shape generation.
\newblock \emph{arXiv preprint arXiv:2408.14732}, 2024.

\bibitem[Xu et~al.(2025)Xu, Xue, Dong, Wan, Zhu, Li, Dou, Lin, Xin, Liu, Wang,
  and Komura]{xu2025meshmosaic}
Rui Xu, Tianyang Xue, Qiujie Dong, Le~Wan, Zhe Zhu, Peng Li, Zhiyang Dou, Cheng
  Lin, Shiqing Xin, Yuan Liu, Wenping Wang, and Taku Komura.
\newblock {MeshMosaic}: Scaling artist mesh generation via local-to-global
  assembly.
\newblock \emph{arXiv preprint arXiv:2509.19995}, 2025.

\bibitem[Xu et~al.(2026)Xu, Qin, Qiao, Dong, Pi, Zhang, Zhang, Xu, Yu, Wang,
  and Komura]{xu2026strips}
Rui Xu, Dafei Qin, Kaichun Qiao, Qiujie Dong, Huaijin Pi, Qixuan Zhang, Longwen
  Zhang, Lan Xu, Jingyi Yu, Wenping Wang, and Taku Komura.
\newblock Strips as tokens: Artist mesh generation with native {UV}
  segmentation.
\newblock \emph{arXiv preprint arXiv:2604.09132}, 2026.

\bibitem[Zhang et~al.(2023)Zhang, Tang, Niessner, and
  Wonka]{zhang2023shape2vecset}
Biao Zhang, Jiapeng Tang, Matthias Niessner, and Peter Wonka.
\newblock {3DShape2VecSet}: A {3D} shape representation for neural fields and
  generative diffusion models.
\newblock \emph{ACM Trans. Graph. (SIGGRAPH)}, 2023.

\bibitem[Zhang et~al.(2024)Zhang, Wang, Zhang, Qiu, Pang, Jiang, Yang, Xu, and
  Yu]{zhang2024clay}
Longwen Zhang, Ziyu Wang, Qixuan Zhang, Qiwei Qiu, Anqi Pang, Haoran Jiang, Wei
  Yang, Lan Xu, and Jingyi Yu.
\newblock {CLAY}: A controllable large-scale generative model for creating
  high-quality {3D} assets.
\newblock \emph{ACM Trans. Graph. (SIGGRAPH)}, 43\penalty0 (4), 2024.

\bibitem[Zhao et~al.(2025)Zhao, Ye, Wang, Liu, Chen, Wang, and
  Zhu]{zhao2025deepmesh}
Ruowen Zhao, Junliang Ye, Zhengyi Wang, Guangce Liu, Yiwen Chen, Yikai Wang,
  and Jun Zhu.
\newblock {DeepMesh}: Auto-regressive artist-mesh creation with reinforcement
  learning.
\newblock In \emph{ICCV}, 2025.

\bibitem[Zhao et~al.(2026)Zhao, Zhang, Long, Zhang, Li, Yang, Zhang,
  Hladk{\'y}, Nie{\ss}ner, and Yang]{zhao2026lato}
Tianhao Zhao, Youjia Zhang, Hang Long, Jinshen Zhang, Wenbing Li, Yang Yang,
  Gongbo Zhang, Jozef Hladk{\'y}, Matthias Nie{\ss}ner, and Wei Yang.
\newblock {LATO}: {3D} mesh flow matching with structured {TOpology} preserving
  {LAtents}.
\newblock \emph{arXiv preprint arXiv:2603.06357}, 2026.

\end{thebibliography}
\bibliographystyle{iclr2027_conference}

\clearpage
\setlength{\textfloatsep}{6pt plus 1pt minus 1pt}
\setlength{\floatsep}{6pt plus 2pt minus 2pt}
\appendix
\section{Additional Method Details} \label{sec:exp:impl}

\paragraph{Hierarchical coordinates.} \label{sec:impl:coordinates}
We treat each reconstructed parent box as a local coordinate frame, mapping its extent along every axis to $[0,Q]$ with $Q=64$ cells per axis before encoding its children.
For node $i$, denote the bounds of this parent frame by $\hat b^{p}_{i,\min}$ and $\hat b^{p}_{i,\max}$.
At the first bbox depth $D_{\mathrm{bbox}}$, the parent frame is the unit cube $[-1,1]^3$; at every finer depth, it is the reconstructed box $\hat b_{\pi(i)}$ of the parent node.
The child box is normalized and discretized within this frame as
\[
  q_{i,\min}=\left\lfloor Q\frac{b_{i,\min}-\hat b^{p}_{i,\min}}
  {\hat b^{p}_{i,\max}-\hat b^{p}_{i,\min}}\right\rfloor,
  \qquad
  q_{i,\max}=\left\lceil Q\frac{b_{i,\max}-\hat b^{p}_{i,\min}}
  {\hat b^{p}_{i,\max}-\hat b^{p}_{i,\min}}\right\rceil.
\]
When constructing training targets, floor and ceiling snap the minimum and maximum corners outward, respectively, so the reconstructed target box $\hat b_i$ conservatively encloses the original geometry.
Targets are constructed from coarse to fine, using each reconstructed box $\hat b_i$ as its children's frame so their coordinates account for the parent's quantization.

To preserve local detail without further vertex quantization, triangle vertices remain continuous and are represented in their reconstructed leaf box as
\[
  \tilde v_{i,k}=2\frac{v_{i,k}-\hat b_{i,\min}}
  {\hat b_{i,\max}-\hat b_{i,\min}}-1,
  \qquad k\in\{1,2,3\}.
\]
For each axis, if the predicted minimum exceeds the predicted maximum, we swap the two coordinates.
Box widths below $10^{-8}$ are treated as $10^{-8}$ when converting between local and global coordinates, avoiding division by zero.

\paragraph{OctBVH VAE.} \label{sec:impl:octbvh}
We use $(D_{\mathrm{full}},D_{\mathrm{bbox}},D_{\max})=(3,6,9)$ to build OctBVH, with a 32-dimensional latent at each occupied node of the depth-$6$ ($64^3$) grid and triangle centroids routed at $512^3$ resolution.
Before constructing the OctBVH, we sort each triangle's corners by their $x$--$y$--$z$ coordinates and apply the same permutation to their vertex IDs.
When multiple triangle centroids fall in the same leaf, we average the triangles' vertices slot by slot after this sorting to form one representative triangle.
Such collisions are very rare due to the high leaf resolution and our dataset filtering.
\Cref{tab:vae-arch} lists the stage-wise channel widths, block counts, and decoder heads of the OctBVH VAE, where all OctFormer blocks use patch size $512$, dilation $8$, and $8$ attention heads.

\begin{table}[htbp]
  \centering
  \setlength{\abovecaptionskip}{0pt}
  \setlength{\belowcaptionskip}{5pt}
  \caption{Architecture of the hierarchical OctBVH VAE across octree depths.}
  \label{tab:vae-arch}
  \tablestyle{4.5pt}{1.15}\fontsize{8}{9.6}\selectfont
  \begin{tabular}{ccccl}
    \toprule
    Depth $d$ & Resolution & Enc. ($C_d$ / blocks) & Dec. ($C_d$ / blocks) & Decoder prediction heads \\
    \midrule
    9 & $512^3$ & $96$ / $2$ & $96$ / $2$ & Bbox, Triangle \\
    8 & $256^3$ & $192$ / $4$ & $192$ / $4$ & Split, Bbox \\
    7 & $128^3$ & $384$ / $4$ & $384$ / $4$ & Split, Bbox \\
    6 & $64^3$  & $768$ / $8$ & $768$ / $8$ & Split, Bbox \\
    \bottomrule
  \end{tabular}
\end{table}

\paragraph{VAE training losses.} \label{sec:impl:vae-losses}
\emph{Bounding boxes.}
Let $h$ be the VAE's decoder feature and
$q=(q_{\min}^{x},q_{\min}^{y},q_{\min}^{z},q_{\max}^{x},q_{\max}^{y},q_{\max}^{z})$
the quantized target box, with each coordinate in $\{0,\ldots,Q\}$.
The causal MLP predicts these six coordinates in order, conditioning each prediction on $h$ concatenated with learned embeddings of the preceding coordinate tokens.
During training, we use teacher forcing to obtain these embeddings from ground-truth coordinates; during inference, we obtain them from previously predicted coordinates.
This captures causal dependencies among coordinates within each box while avoiding the cost of global autoregressive generation across boxes.
The cross-entropy loss is
\[
  \mathcal{L}_{\mathrm{bbox}}
  =-\sum_{j=1}^{6}
  \log p_\theta(q_j\mid h,q_{<j}).
\]
Here, $p_\theta(q_j\mid h,q_{<j})$ is the probability assigned by the causal MLP with parameters $\theta$ to the target coordinate token $q_j$, conditioned on the decoder feature $h$ and preceding coordinate tokens $q_{<j}$.

\emph{Triangle coordinates.}
For the triangle losses below, we write $v_k$ for the ground-truth leaf-local coordinate $\tilde v_{i,k}$ defined in \cref{sec:impl:coordinates}, omitting the node index, and $\hat{v}_k$ for its prediction, where $k\in\{1,2,3\}$.
Both are expressed in the same reconstructed ground-truth leaf frame; hats denote predicted quantities throughout these triangle losses.
With corner correspondence fixed by preprocessing, the coordinate loss is
\[
  \mathcal{L}_{\mathrm{mse}}
  =\sum_{k=1}^{3}
  \|\hat{v}_k-v_k\|_2^2.
\]

\emph{Normal loss.}
Define the unnormalized target normal
$n=(v_2-v_1)\times(v_3-v_1)$,
and define $\hat{n}$ analogously from the predicted corners $\hat{v}_k$.
The normal loss is the cosine distance,
\[
  \mathcal{L}_{\mathrm{normal}}
  =1-\frac{\hat{n}^{\top}n}
  {\|\hat{n}\|_2\|n\|_2}.
\]

\emph{Edge-length and area losses.}
Let $s_k$ and $\hat{s}_k$ be the ground-truth and predicted edge lengths, each sorted in ascending order, and let $A=\tfrac12\|n\|_2$ and $\hat{A}=\tfrac12\|\hat{n}\|_2$ be the corresponding areas.
Using the smooth $L_1$ penalty $\rho$ with unit transition threshold, we define
\[
  \mathcal{L}_{\mathrm{edge}}
  =\frac{1}{3}\sum_{k=1}^{3}\rho(\hat{s}_k-s_k),
  \qquad
  \mathcal{L}_{\mathrm{area}}
  =\rho(\hat{A}-A).
\]
The combined triangle objective is
\[
  \mathcal{L}_{\mathrm{tri}}
  =\lambda_{\mathrm{mse}}\mathcal{L}_{\mathrm{mse}}
  +\lambda_{\mathrm{nrm}}\mathcal{L}_{\mathrm{normal}}
  +\mathcal{L}_{\mathrm{edge}}+\mathcal{L}_{\mathrm{area}}.
\]

\emph{KL regularization.}
The encoder defines a diagonal Gaussian latent posterior $q_\phi(z)=\mathcal{N}(\mu,\operatorname{diag}(\sigma^2))$.
We regularize this posterior toward the standard normal prior $p(z)=\mathcal{N}(0,I)$:
\[
  \mathcal{L}_{\mathrm{KL}}
  =D_{\mathrm{KL}}\!\left(q_\phi(z)\,\|\,p(z)\right).
\]
In training, this term is normalized by the latent dimension and averaged over occupied latent nodes.

\paragraph{EdgeMatch.} \label{sec:impl:edgematch}
EdgeMatch uses an OctBVH U-Net encoder to extract 64-dimensional corner features shared by the denoising and matching heads.
Denoised coordinates are used for candidate retrieval and final vertex averaging.
The $F_{\mathrm{match}}$ uses the squared feature differences of the two matched endpoint pairs.
For the correspondence $(a\leftrightarrow c,b\leftrightarrow d)$, let $u=(h_a-h_c)^2$ and $v=(h_b-h_d)^2$.
The scoring function is
\[
  F_{\mathrm{match}}(h_a,h_c;\,h_b,h_d)
  =\operatorname{sigmoid}\!\left(\operatorname{MLP}(\operatorname{Concat}(u+v,\,|u-v|))\right).
\]
Squares and absolute values are element-wise.
The symmetric input makes $F_{\mathrm{match}}$ invariant to exchanging the two matched endpoint pairs.
Binary cross-entropy supervises the larger logits of endpoint correspondence with the ground-truth half-edge pair label.
The denoising head applies $\tanh$ to its output and scales it by $0.05$ to obtain corner offsets, trained with an MSE loss.
The denoising and matching heads are trained with balanced positive and negative half-edge pairs on ground-truth triangle soups perturbed by Gaussian vertex noise, where the noise level is sampled as $\sigma\sim\mathcal{U}[0.004,0.020]$ for each shape.

For each half-edge, we retrieve its $k=20$ nearest neighbours by denoised edge-midpoint distance and retain candidates with confidence above $0.5$.
Blossom computes a maximum-weight matching on this candidate graph.
We first check the pairs selected by Blossom, then the remaining eligible pairs, processing each group from highest to lowest confidence.
An incremental union--find structure tests both endpoint merges together against the current vertex groups, rejecting collapsed triangles, non-manifold edges, duplicate faces, and merges closing non-orientable loops before committing a merge.
Specifically, a parity union--find over faces tracks relative flips imposed by each two-face edge (same-direction traversal requires a flip; opposite does not) and rejects proposals that create odd-parity cycles.
Each half-edge can belong to only one accepted pair; if a pair is rejected, its half-edges can still match other candidates.
The final matching may therefore differ from the initial Blossom solution, after which Trimesh's \texttt{fix\_normals()} unifies face normals per connected component.

\section{Experimental Details} \label{sec:exp:settings}

\paragraph{Dataset curation.} \label{sec:exp:curation}
We curate our training data from TRELLIS-500K~\citep{xiang2025trellis}, starting with $450{,}384$ successfully downloaded meshes.
We retain meshes with $100$--$20{,}000$ faces to focus on compact meshes.
We then apply leaf-collision checks to limit locally dense tessellations and triangle aggregation in OctBVH, followed by mesh-quality checks.
For the \textit{one-triangle-per-leaf} leaf collision budget, we limit the excess face count and area to $5\%$ of all faces and surface area.
Mesh-quality checks require slender-face ratios, the degenerate-face removal ratio, and the non-manifold-edge ratio to be at most $5\%$, and the vertex-to-face ratio to be at most $1$.
\Cref{tab:dataset-filtering} summarizes the cumulative filtering process, which retains $175{,}039$ training meshes and $1{,}373$ held-out Toys4K evaluation meshes under the identical pipeline.

\begin{table}[htbp]
  \centering
  \small
  \caption{Dataset filtering for TRELLIS-500K training data and held-out Toys4K evaluation data. Removed counts meshes excluded at that stage; remaining counts meshes passing all stages up to and including that row.}
  \label{tab:dataset-filtering}
  \begin{tabular}{lrrrr}
    \toprule
    \multirow{2}{*}{Filtering}
      & \multicolumn{2}{c}{TRELLIS-500K}
      & \multicolumn{2}{c}{Toys4K} \\
    \cmidrule(lr){2-3}\cmidrule(lr){4-5}
      & Removed & Remaining & Removed & Remaining \\
    \midrule
    Initial assets & -- & 450,384 & -- & 3,229 \\
    Face count ($100$--$20{,}000$) & 161,941 & 288,443 & 1,081 & 2,148 \\
    Leaf collisions ($\le 5\%$) & 75,075 & 213,368 & 464 & 1,684 \\
    Mesh quality & 38,329 & 175,039 & 311 & 1,373 \\
    \bottomrule
  \end{tabular}
\end{table}

\paragraph{Baselines.}
We compare VAE reconstruction against MeshGPT~\citep{siddiqui2024meshgpt}, PivotMesh~\citep{weng2025pivotmesh}, TRELLIS~\citep{xiang2025trellis}, LATO~\citep{zhao2026lato}, and MeshFlow~\citep{li2026meshflow}.
For pointcloud-conditioned generation, we compare against autoregressive methods, including MeshAnything V2~\citep{chen2025meshanythingv2}, PivotMesh~\citep{weng2025pivotmesh}, BPT~\citep{weng2025compressive}, TreeMeshGPT~\citep{lionar2025treemeshgpt}, DeepMesh~\citep{zhao2025deepmesh}, MeshRipple~\citep{lin2026meshripple}, and FastMesh~\citep{kim2026fastmesh}, as well as the flow-based MeshFlow~\citep{li2026meshflow}.
For image-conditioned generation, we include TRELLIS~\citep{xiang2025trellis} and TRELLIS.2~\citep{xiang2025trellis2} as dense-mesh references, cascade baselines that feed point clouds sampled from TRELLIS-generated meshes into MeshFlow~\citep{li2026meshflow} or BPT~\citep{weng2025compressive}, and the native image-conditioned topology generator LATO.2~\citep{long2026lato2}.
LATO.2 is concurrent work, and its comparison results are included for reference only.

\paragraph{Conditional flow models.}
The sparse-structure and structured-latent models adopt the identical architecture of TRELLIS.2~\citep{xiang2025trellis2} ($30$ blocks, $1{,}536$ channels, $12$ heads), fine-tuned to generate $64^3$ triangle-centroid occupancy and $32$-channel depth-$6$ OctBVH latents.
For pointcloud conditioning, the $40{,}960$ oriented surface samples are encoded into $2{,}048$ conditioning tokens.
For image conditioning, we render each training mesh from 16 viewpoints and encode the rendered images with a frozen DINOv3 encoder~\citep{simeoni2025dinov3}.

\paragraph{Optimization and inference.}
All models are optimized with AdamW and a per-GPU batch size of $8$.
For the OctBVH VAE and EdgeMatch, we use a learning rate of $10^{-4}$ and weight decay of $10^{-3}$; the VAE loss weights are $\lambda_{\mathrm{kl}}=10^{-6}$, $\lambda_{\mathrm{mse}}=10$, and $\lambda_{\mathrm{nrm}}=4$, with unit weights on the split, box, edge, and area terms.
The flow models use a learning rate of $10^{-4}$, weight decay of $10^{-2}$, and condition dropout $p_{\mathrm{uncond}}=0.1$.
The VAE is trained for 1 week on 16 H20 GPUs, EdgeMatch for 3 days on 8 H20 GPUs, and the structure and latent flows for 1 week on 16 and 32 H20 GPUs, respectively.
At inference, we use an Euler solver with 25 steps per stage.
For pointcloud conditioning, the classifier-free guidance strength is $3.0$ in both stages; for image conditioning, it is $2.5$ for the structure stage and $3.0$ for the latent stage.

\section{Evaluation Metrics and Protocols} \label{sec:exp:metrics}

\subsection{Geometric Metrics}
For geometric evaluation, we sample $10^{5}$ points from each of the predicted and ground-truth mesh surfaces, yielding point sets $P$ and $Q$, respectively.
For each $p\in P$, let $q_p=\arg\min_{q\in Q}\|p-q\|_2$ denote its nearest neighbor in $Q$, and define $p_q$ analogously for each $q\in Q$.
Let $\mathbf{n}_p$ and $\mathbf{n}_q$ denote the corresponding unit surface normals.
We report Chamfer Distance (CD), Hausdorff Distance (HD), and Normal Consistency (NC):
\begin{align}
\mathrm{CD}(P,Q)
&= \frac{1}{2}\left(
\frac{1}{|P|}\sum_{p\in P}\|p-q_p\|_2
+ \frac{1}{|Q|}\sum_{q\in Q}\|q-p_q\|_2
\right), \label{eq:metric-cd} \\
\mathrm{HD}(P,Q)
&= \max\left\{
\max_{p\in P}\|p-q_p\|_2,\;
\max_{q\in Q}\|q-p_q\|_2
\right\}, \label{eq:metric-hd} \\
\mathrm{NC}(P,Q)
&= \frac{1}{2}\left(
\frac{1}{|P|}\sum_{p\in P}\left|\mathbf{n}_p^{\top}\mathbf{n}_{q_p}\right|
+ \frac{1}{|Q|}\sum_{q\in Q}\left|\mathbf{n}_q^{\top}\mathbf{n}_{p_q}\right|
\right). \label{eq:metric-nc}
\end{align}
CD uses unsquared Euclidean distances, HD is evaluated on the sampled point sets, and NC uses absolute dot products to be invariant to normal orientation.
Lower CD and HD and higher NC indicate better geometric agreement.

\subsection{Topology and Surface-Area Metrics}
Chamfer Distance does not fully characterize connectivity defects or repeated surface coverage, so \cref{fig:method-comparison} additionally reports non-manifold edge percentages and unsupported and redundant area ratios.

\paragraph{Non-manifold edge ratio.}
An edge is \emph{non-manifold} when it is shared by three or more faces; we report the percentage of such edges among all distinct edges.

\paragraph{Non-manifold vertices and winding consistency.}
A vertex is \emph{non-manifold} if the adjacency graph of its incident faces (its vertex link) fails to form a single simple cycle for an interior vertex or a single simple path for a boundary vertex, which captures ``bowtie'' vertices shared only at a point.
A mesh is \emph{winding-consistent} if every manifold edge shared by two faces is traversed in opposite directions by its two incident triangles.

\paragraph{Boundary edges and connected components.}
An edge is a \emph{boundary edge} if it is incident to exactly one face; we report the percentage of boundary edges among all distinct edges.
The number of \emph{connected components} is counted using shared-edge adjacency between faces (faces sharing only a single vertex are not considered connected).

\paragraph{Unsupported and redundant predicted area.} \label{sec:exp:area-matching}
We sample points on each triangle and divide triangle area equally among its samples; overlapping triangles contribute area separately.
After normalizing meshes to the unit sphere, predicted and reference samples may match if they are within $0.02$ of each other ($1\%$ of the sphere diameter).
We maximize the total matched area while allowing each sample's area to be used at most once.
For example, two predicted triangles covering the same reference patch must share that patch's area budget.

\emph{Unsupported} is the predicted area with no reference area within this distance.
\emph{Redundant} is the predicted area that has nearby reference samples but remains unmatched because their area budget is insufficient.
We divide each quantity by the total predicted triangle area and report the resulting percentage, averaged over meshes.
Redundant area indicates excess local coverage, and unsupported area indicates predicted surface area without nearby reference support, so lower values are better for both.

\subsection{Image-Conditioned Evaluation} \label{sec:exp:image-protocol}

\paragraph{Image-agreement metrics.}
ULIP-Sim and Uni3D-Sim are cosine similarities between an embedding of the generated shape and an embedding of the conditioning image in a joint space, following the protocol of~\citep{wang2026nexus}.
ULIP-Sim uses ULIP-2 PointBERT with a ViT image encoder, and Uni3D-Sim uses Uni3D-g with an EVA-CLIP image encoder.
For both, we sample $10{,}000$ surface points from the generated mesh and normalize them to the unit sphere.

\paragraph{Normal-map FID.}
We render four double-sided normal maps per mesh at $512^2$ from an orbit at fixed elevation, extract Inception-v3 features, and compute FID between the ground-truth and generated image sets.
Normal-map FID measures rendered appearance under this protocol and does not directly assess mesh connectivity.

\section{More Results} \label{sec:exp:applications}

\paragraph{EdgeMatch Ablation on Generated Soups.}
As illustrated in \cref{tab:ablation-edgematch-real}, we evaluate EdgeMatch on real VAE-decoded and pointcloud-generated soups across Toys4K.
Each soup triangle is matched to its mutual nearest ground-truth face if all three corners lie within $\tau = 0.02$ in $[-1,1]^3$, defining ground-truth half-edge pairs from shared manifold edges ($94.3\%$ face coverage on VAE soups; $36.5\%$ on pointcloud soups due to re-triangulation).
One-to-one matching and topology checks yield the main gains by rejecting false distance-welding merges; the learned heads show little change on low-error VAE soups, but further improve precision and F1 on noisier flow-generated soups.

\begin{table}[htbp]
  \centering
  \small
  \caption{Ablation of EdgeMatch components on real VAE-decoded and pointcloud-generated triangle soups across Toys4K. Best results are highlighted in light blue.}
  \label{tab:ablation-edgematch-real}
  \begin{tabular}{lcccccc}
    \toprule
    \multirow{2}{*}{Variant}
      & \multicolumn{3}{c}{VAE decoded soups (\%)}
      & \multicolumn{3}{c}{Pointcloud generated soups (\%)} \\
    \cmidrule(lr){2-4}\cmidrule(lr){5-7}
      & P $\uparrow$ & R $\uparrow$ & F1 $\uparrow$
      & P $\uparrow$ & R $\uparrow$ & F1 $\uparrow$ \\
    \midrule
    Baseline (distance welding) & 33.39 & \best{99.97} & 43.94 & 36.82 & \best{98.62} & 47.20 \\
    + One-to-one match          & 96.35 & 97.29 & 96.81 & 82.25 & 75.62 & 78.46 \\
    + Topology                  & \best{97.48} & 96.96 & \best{97.21} & 85.34 & 74.91 & 79.28 \\
    + Blossom                   & 97.29 & 96.96 & 97.12 & 84.32 & 74.13 & 78.42 \\
    + Matching head             & 97.39 & 96.20 & 96.78 & 86.10 & 75.06 & 79.72 \\
    + Denoising head     & 97.39 & 96.20 & 96.78 & \best{86.10} & 75.06 & \best{79.72} \\
    \bottomrule
  \end{tabular}
\end{table}

\paragraph{Unfiltered Toys4K evaluation.}
To assess sensitivity to dataset filtering, we remove both the leaf-collision ($\le 5\%$) and mesh-quality filters on Toys4K while retaining the $100$--$20{,}000$ face-count bound (\cref{tab:dataset-filtering}), yielding $2{,}148$ evaluation meshes.
As shown in \cref{tab:unfiltered-toys4k}, \bvhmesh remains best on all three metrics in VAE reconstruction, and achieves the best CD and NC with competitive HD in pointcloud-conditioned generation despite being trained only on curated meshes (note that LATO.2 includes Toys4K in its training data~\citep{long2026lato2}).

\begin{table}[htbp]
  \centering
  \small
  \caption{Evaluation on the unfiltered Toys4K set ($2{,}148$ meshes with $100$--$20{,}000$ faces, without leaf-collision or mesh-quality filtering). Best results within each setting are highlighted in light blue.}
  \label{tab:unfiltered-toys4k}
  \begin{tabular}{llccc}
    \toprule
    Setting & Method & CD $\downarrow$ & HD $\downarrow$ & NC $\uparrow$ \\
    \midrule
    \multirow{3}{*}{VAE reconstruction}
      & MeshFlow & 8.18 & 44.22 & 0.926 \\
      & LATO     & 4.91 & 57.72 & 0.950 \\
      & Ours     & \best{4.88} & \best{29.42} & \best{0.965} \\
    \midrule
    \multirow{3}{*}{Pointcloud generation}
      & MeshFlow & 11.23 & \best{63.52} & 0.881 \\
      & LATO.2   & \best{8.88} & 79.53 & 0.880 \\
      & Ours     & \best{8.88} & 72.40 & \best{0.922} \\
    \bottomrule
  \end{tabular}
\end{table}

\paragraph{Additional topology metrics.}
\Cref{tab:full-topology-comparison} reports additional topology and surface-area metrics on the held-out Toys4K dataset, complementing \cref{fig:method-comparison}.
Although vertex-first baselines exhibit lower boundary-edge ratios and fewer connected components, this arises from indiscriminate over-connection that hides open boundaries behind $11.50\%$--$33.37\%$ non-manifold edges, $5.65\%$--$25.69\%$ redundant surface area, and $102.18$--$1{,}030.98$ non-manifold vertices per mesh.
In contrast, EdgeMatch enforces zero non-manifold edges and vertices and $100\%$ winding consistency by leaving ambiguous or mismatched half-edges unmerged as clean local boundaries rather than forcing invalid connections, resulting in higher boundary-edge ratios (e.g., $22.44\%$ vs.\ $2.19\%$ for MeshFlow in pointcloud generation) as an explicit trade-off for strict manifoldness.

\begin{table}[htbp]
  \centering
  \caption{Comparison of topology and surface-area metrics on the held-out Toys4K dataset, averaged per mesh. Non-manifold vertices and components are mean counts per mesh; all other columns are percentages. Best results within each setting are highlighted in light blue.}
  \label{tab:full-topology-comparison}
  \tablestyle{3pt}{1.15}\fontsize{8}{9.6}\selectfont
  \begin{tabular}{llccccccc}
    \toprule
    \multirow{2}{*}{Task} & \multirow{2}{*}{Method}
      & Non-manif. & Non-manif. & Winding & Boundary & \multirow{2}{*}{Comp. $\downarrow$} & Unsupp. & Redund. \\
      & & edges (\%) $\downarrow$ & verts $\downarrow$ & cons. (\%) $\uparrow$ & edges (\%) $\downarrow$ & & area (\%) $\downarrow$ & area (\%) $\downarrow$ \\
    \midrule
    \multirow{3}{*}{VAE recon.}
      & MeshFlow & 16.36 & 913.53 & 16.02 & \best{1.71} & 12.16 & 4.62 & 10.08 \\
      & LATO     & 29.71 & 878.15 & 99.42 & 2.47 & \best{8.46} & \best{1.39} & 19.08 \\
      & Ours     & \best{0.00} & \best{0.00} & \best{100.00} & 5.52 & 9.61 & 1.41 & \best{0.72} \\
    \midrule
    \multirow{3}{*}{Pointcloud gen.}
      & MeshFlow & 11.50 & 102.18 & 22.72 & \best{2.19} & \best{7.36} & 12.13 & 5.65 \\
      & LATO.2   & 33.37 & 1{,}030.98 & 0.00 & 11.40 & 27.97 & \best{4.60} & 25.69 \\
      & Ours     & \best{0.00} & \best{0.00} & \best{100.00} & 22.44 & 28.14 & 6.98 & \best{5.61} \\
    \bottomrule
  \end{tabular}
\end{table}

\paragraph{Standalone EdgeMatch on external triangle soups.}
Because EdgeMatch operates solely on triangle soups without relying on upstream latents, it can serve as a standalone post-processor for external soup generators.
We apply our frozen EdgeMatch (without retraining or fine-tuning) to raw triangle soups generated by MeshFlow~\citep{sun2026meshflow} across four ShapeNet categories (bench, chair, lamp, and table; $800$ generated meshes) under its evaluation protocol, comparing against MeshFlow's own post-processing: vertex merging of quantized coincident vertices, and its pretrained vertex denoiser followed by vertex merging.
As shown in \cref{tab:edgematch-standalone}, EdgeMatch eliminates all non-manifold edges and vertices, sharply reduces boundary edges ($90.81\% \rightarrow 37.10\%$) and disconnected components ($380.65 \rightarrow 28.59$), and preserves distributional quality (1-NNA, where $50\%$ is ideal).

\begin{table}[htbp]
  \centering
  \caption{Standalone zero-shot evaluation of frozen EdgeMatch on raw triangle soups generated by MeshFlow~\citep{sun2026meshflow} across four ShapeNet categories ($800$ meshes). Best results are highlighted in light blue (for 1-NNA, closer to $50\%$ is better).}
  \label{tab:edgematch-standalone}
  \tablestyle{3.5pt}{1.15}\fontsize{8}{9.6}\selectfont
  \begin{tabular}{lccccc}
    \toprule
    \multirow{2}{*}{Method}
      & Non-manif. & Non-manif. & Boundary & \multirow{2}{*}{Comp. $\downarrow$} & \multirow{2}{*}{1-NNA (\%) $\rightarrow 50$} \\
      & edges (\%) $\downarrow$ & verts $\downarrow$ & edges (\%) $\downarrow$ & & \\
    \midrule
    MeshFlow + Vertex Merging            & 0.0080 & 37.96  & 99.88 & 467.47 & \best{55.35} \\
    MeshFlow + Denoiser + Vertex Merging & 1.7674 & 178.53 & 90.81 & 380.65 & 57.24 \\
    MeshFlow + EdgeMatch (Ours)          & \best{0.0000} & \best{0.00} & \best{37.10} & \best{28.59} & 55.37 \\
    \bottomrule
  \end{tabular}
\end{table}

\paragraph{Runtime comparison with parallel flow baselines.}
\Cref{tab:runtime-parallel} compares end-to-end inference time against parallel flow baselines on the same $100$ Toys4K shapes on an NVIDIA RTX 5090 GPU (batch size $1$).
While BVHMesh maintains near-constant latency across face counts and is much faster than sequential autoregressive decoders (\cref{fig:inference-time}), it is slower than lighter parallel flow models such as MeshFlow~\citep{li2026meshflow} and LATO.2~\citep{long2026lato2} due to backbone scale: our two $1.3\text{B}$ TRELLIS.2 DiT flow models account for ${\sim}84\%$ of total runtime, whereas OctBVH decoding and EdgeMatch stitching take only ${\sim}14.5\%$.

\begin{table}[htbp]
  \centering
  \caption{Runtime comparison against parallel flow baselines on the same $100$ Toys4K shapes (NVIDIA RTX 5090, batch size $1$). Best results are highlighted in light blue.}
  \label{tab:runtime-parallel}
  \tablestyle{6pt}{1.15}\fontsize{8}{9.6}\selectfont
  \begin{tabular}{lrrr}
    \toprule
    Method & Flow params (M) & Mean time (s) $\downarrow$ & Median time (s) $\downarrow$ \\
    \midrule
    MeshFlow~\citep{li2026meshflow} & 895.61 & \best{3.26} & \best{3.21} \\
    LATO.2~\citep{long2026lato2}    & 382.95 & 4.55 & 3.68 \\
    Ours                            & 2{,}584.43 & 14.80 & 12.67 \\
    \bottomrule
  \end{tabular}
\end{table}

\begin{figure}[htbp]
  \vspace{0pt}%
  \setlength{\abovecaptionskip}{4pt}
  \setlength{\belowcaptionskip}{0pt}
  \centering
  \includegraphics[width=\linewidth]{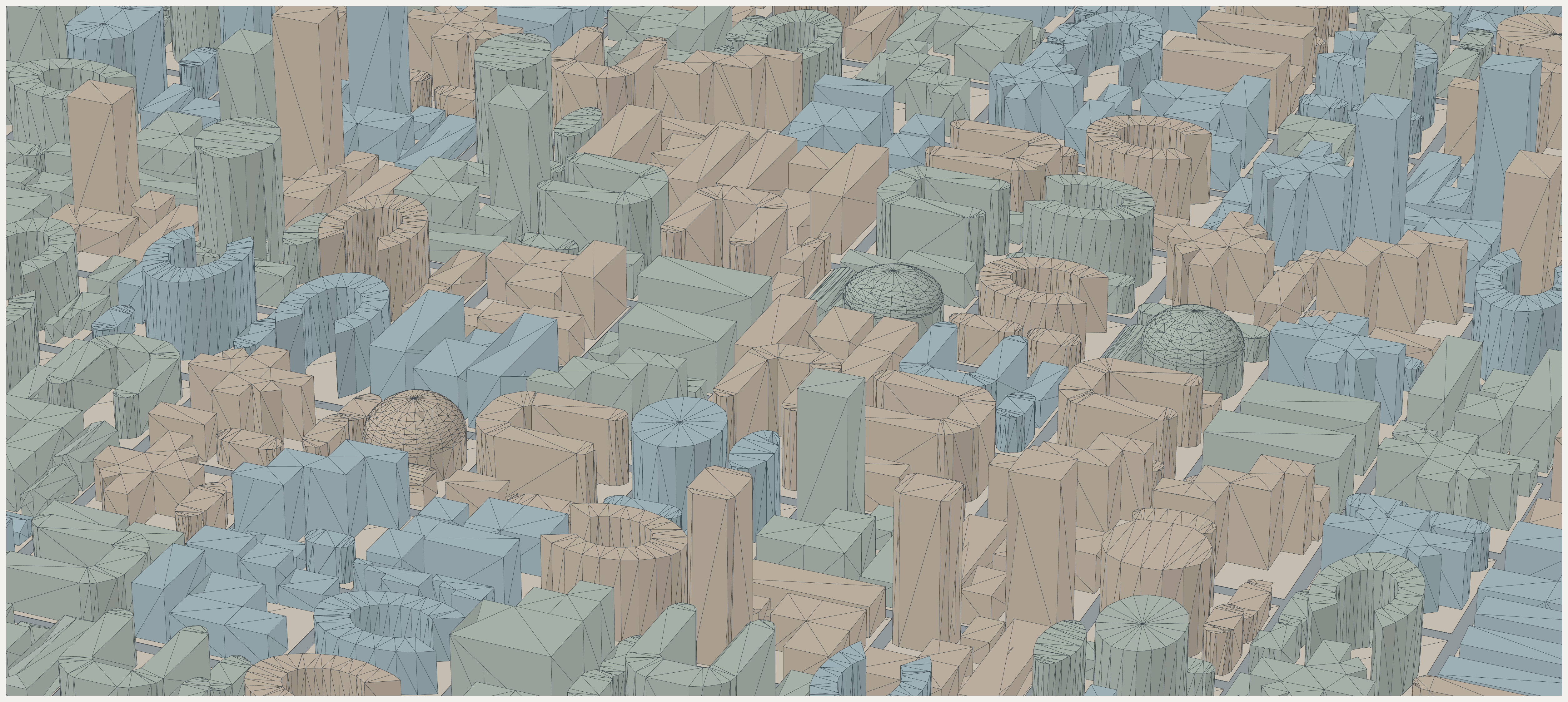}
  \captionof{figure}{City-level mesh generation from procedural OSM2World scenes. \looseness=-1}
  \label{fig:city-generation}
  \par\vspace{0pt}%
\end{figure}

\begin{figure}[htbp]
  \vspace{0pt}%
  \setlength{\abovecaptionskip}{4pt}
  \setlength{\belowcaptionskip}{0pt}
  \centering
  \includegraphics[width=\linewidth]{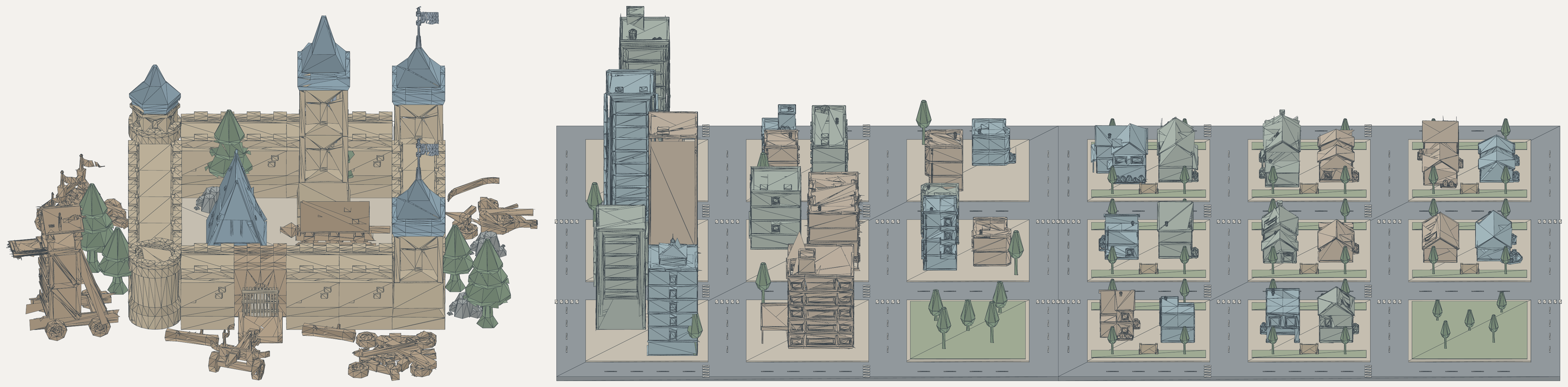}
  \captionof{figure}{Scene-level mesh generation using Kenney assets for point-cloud conditioning. Generated components form a castle (left) and adjoining commercial and suburban neighborhoods (right). \looseness=-1}
  \label{fig:scene-generation}
  \par\vspace{0pt}%
\end{figure}

\paragraph{City- and scene-level mesh generation.}
Efficient generation at higher face counts also enables BVHMesh to support city- and scene-level content creation through modular generation and assembly.
For the city in \cref{fig:city-generation}, we construct procedural source scenes with OSM2World~\citep{osm2world}, sample a conditioning point cloud for each land parcel, and generate the parcels independently before assembling them into a city.
For the scenes in \cref{fig:scene-generation}, we use Kenney assets~\citep{kenneyassets} as source geometry for point-cloud conditioning and arrange the generated components into a castle and adjoining commercial and suburban neighborhoods.
These examples illustrate how generated meshes can be composed into larger environments with varied building forms and detailed scene elements.
\looseness=-1


\begin{figure}[h!]
  \setlength{\abovecaptionskip}{4pt}
  \setlength{\belowcaptionskip}{0pt}
  \centering
  \includegraphics[width=\linewidth]{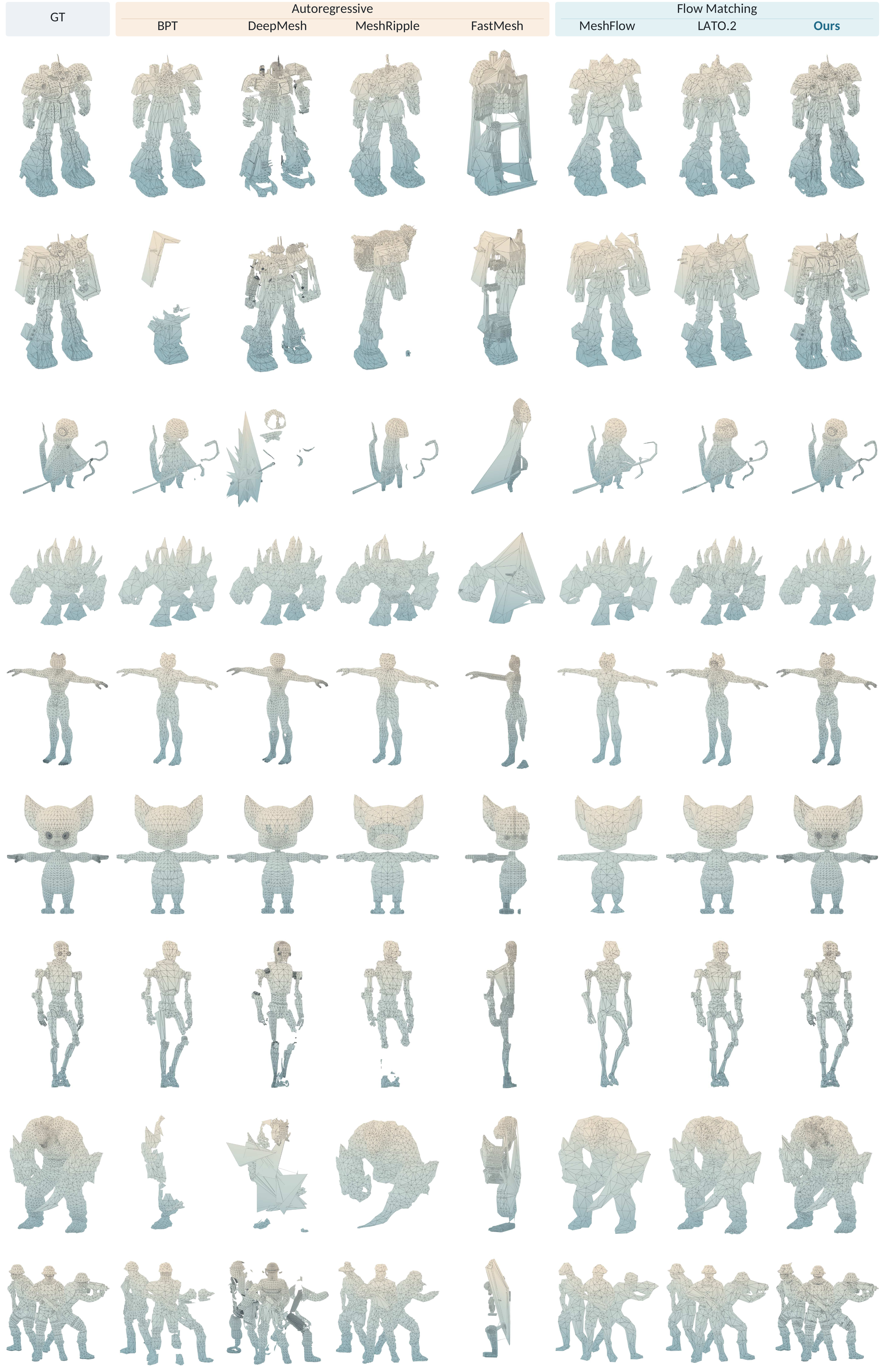}
  \caption{More pointcloud-conditioned generation results.\looseness=-1}
  \label{fig:pc-gallery-appendix}
\end{figure}

\begin{figure}[h!]
  \setlength{\abovecaptionskip}{4pt}
  \setlength{\belowcaptionskip}{0pt}
  \centering
  \includegraphics[width=\linewidth]{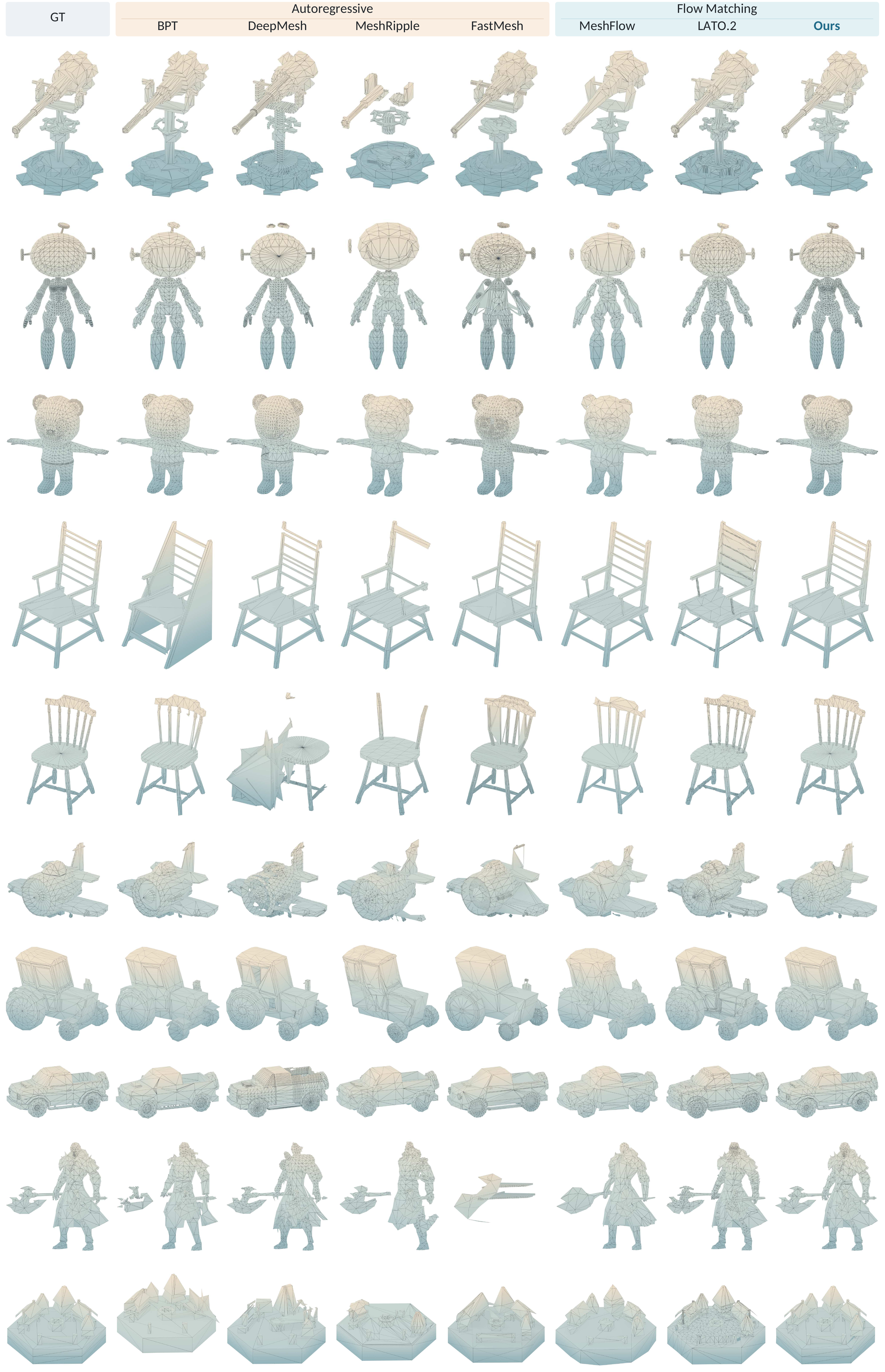}
  \caption{More pointcloud-conditioned generation results. \looseness=-1}
  \label{fig:pc-gallery-appendix-2}
\end{figure}

\paragraph{More pointcloud-conditioned comparisons} \label{sec:exp:pc-additional}
We present more pointcloud-conditioned generation results in \cref{fig:pc-gallery-appendix,fig:pc-gallery-appendix-2}.

\begin{figure}[h!]
  \setlength{\abovecaptionskip}{4pt}
  \setlength{\belowcaptionskip}{0pt}
  \centering
  \includegraphics[width=\linewidth,height=0.96\textheight,keepaspectratio]{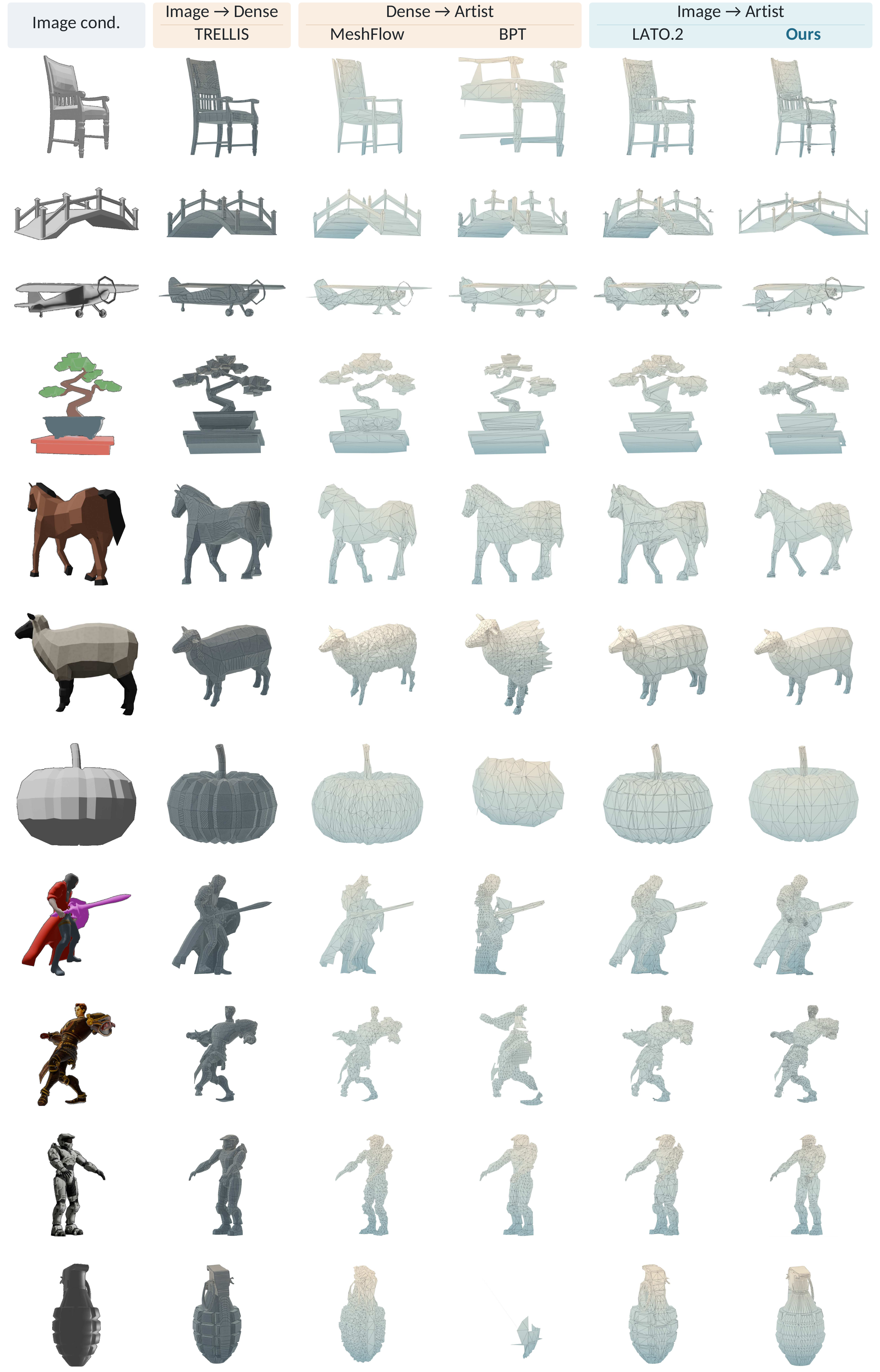}
  \caption{More image-conditioned generation results. \looseness=-1}
  \label{fig:img-gallery-appendix}
\end{figure}

\paragraph{More image-conditioned comparisons} \label{sec:exp:img-additional}
We present more image-conditioned examples in \cref{fig:img-gallery-appendix}.
MeshFlow and BPT use point clouds sampled from TRELLIS-generated meshes; LATO.2 and our method use image conditioning directly.

\end{document}